\documentclass[final,5p,times]{elsarticle}

\usepackage{amsmath,amssymb,amsfonts,amsthm}
\usepackage{graphicx}
\graphicspath{{./}}
\usepackage{booktabs}
\usepackage{longtable}
\usepackage{algorithm}
\usepackage[noend]{algpseudocode}
\usepackage[hidelinks]{hyperref}
\usepackage{url}
\usepackage{subcaption}
\usepackage{bm}
\usepackage{siunitx}
\usepackage{float}
\usepackage{rotating}
\usepackage{pdflscape}
\usepackage{enumitem}
\usepackage{stfloats}
\usepackage{placeins}
\usepackage{morefloats}

\newtheorem{proposition}{Proposition}
\theoremstyle{definition}
\newtheorem{definition}{Definition}
\theoremstyle{remark}

\newcommand{\sig}{\operatorname{sig}}
\newcommand{\Jlcb}{J_{\mathrm{lcb}}}

\newcommand{\JO}{J_{O}}
\newcommand{\JX}{J_{X}}
\newcommand{\Jhat}{\hat{J}}
\newcommand{\shat}{\hat{s}}
\newcommand{\chat}{\hat{c}}
\newcommand{\etag}{\eta_{g}}
\newcommand{\Ecal}{\mathbb{E}}
\newcommand{\Prob}{\mathbb{P}}

\newcommand{\WL}[2]{#1\,/\,#2}

\journal{Aerospace Science and Technology}

\begin{document}
\begin{frontmatter}

\begin{highlights}
\item A camber-thickness parameterisation gives a valid airfoil for every parameter vector.
\item Under XFoil, one oracle call beats all baselines after 64 calls on 99/100 conditions.
\item On 105 unseen AirFRANS sections, CRARL's 64 calls match the best 500-call gain.
\item A procedure-level certificate against XFoil remains valid for the optimised design.
\end{highlights}

\title{CRARL: Certified, Reliability-Aware Amortised Optimisation of Airfoil Shapes}

\author[ref1]{Piyush~S.~Bhati}
\author[ref1]{Taksh~A.~Mehta}
\author[ref2]{Harshal~D.~Akolekar\corref{cor1}}
\address[ref1]{Department of Computer Science \& Engineering, Indian Institute of Technology Jodhpur, Jodhpur, India}
\address[ref2]{Department of Aerospace Engineering, Indian Institute of Technology Jodhpur, Jodhpur, India}
\cortext[cor1]{Corresponding author}

\begin{abstract}
Surrogate-driven shape optimisation has been extensively useful for improving the performance of airfoils employed in a wide variety of applications, replacing costly flow analyses of airfoil cross-sections with fast predictions across many operating conditions. However, three difficulties limit how far its results can be trusted: (i)~conventional airfoil parameterisations can yield self-intersecting shapes, (ii)~the optimiser improves on surrogate feedback, possibly exploiting error-prone predictions or moving into regions where the labels used to train the surrogate are themselves unreliable, and (iii)~the final design is returned without a quantitative statement of its reliability. These difficulties motivate four requirements for a reliable optimiser: a valid geometry parameterisation, plausible designs, uncertainty-aware prediction, and a reliability guarantee for the returned design. We propose \textbf{CRARL (Certified, Reliability-Aware, Amortised, Risk-averse Learning)}, which addresses each requirement with a distinct mechanism: (i)~a camber-thickness class-shape transformation (CT-CST) under which every parameter vector yields an airfoil free of self-intersection, (ii)~a corpus of real sections from which the training shapes and every search start are drawn, (iii)~a quantile ensemble that predicts lift and the logarithm of drag, so epistemic uncertainty is measured by disagreement between its members, together with a reliability head that predicts the confidence of the analysis, and (iv)~a conformal certificate calibrated against an out-of-loop solver that provides a finite-sample distribution-free lower bound on the performance of the selected design. An amortised policy proposes a design in a single forward pass, so most of the search is completed before any costly analysis is called. On 100 held-out operating conditions, with NeuralFoil as the metered oracle, the design CRARL returns after a single oracle call is preferred by XFoil on 99 conditions to the design of each baseline after 64 calls. It matches the design that sequential quadratic programming reaches after 564 calls. The certificate holds on 92\% of held-out conditions at a nominal level of 90\%.
\end{abstract}

\begin{keyword}
Airfoil Shape Optimisation \sep Surrogate-based Optimisation \sep Conformal Prediction \sep Amortised Optimisation \sep Uncertainty Quantification
\end{keyword}

\end{frontmatter}

\section*{Nomenclature}
\addcontentsline{toc}{section}{Nomenclature}

\newlength{\nomlab}
\setlength{\nomlab}{0.19\columnwidth}
\newenvironment{nomlist}
  {\begin{description}[style=multiline,leftmargin=\dimexpr\nomlab+0.6em\relax,
      labelwidth=\nomlab,labelsep=0.6em,font=\normalfont,
      itemsep=0.5pt,parsep=0pt,topsep=2pt,partopsep=0pt,align=left]}
  {\end{description}}
\newcommand{\nomhead}[1]{\par\vspace{3pt}\noindent\textbf{#1}\par\vspace{1pt}}

{\footnotesize
\nomhead{Roman symbols}
\begin{nomlist}
\item[$a$] Admissibility flag returned by the metered oracle
\item[$B$] Oracle budget, in billed calls
\item[$B_i$] Bernstein basis polynomial of index $i$
\item[$c$] Airfoil chord length [\si{\meter}]
\item[$c_i$] Camber weight of index $i$
\item[$\chat$] Predicted analysis confidence (reliability head)
\item[$C(x)$] Class function of the shape transformation
\item[$C_D$] Drag coefficient
\item[$C_L$] Lift coefficient
\item[$\bar C_{L,q}, \bar C_{D,q}$] Member-averaged $q$-quantiles of lift and drag
\item[$d$] RMS difference between the ordinates of two sections
\item[$E$] Number of ensemble members in the surrogate
\item[$\mathcal{F}$] Feasible set of a task
\item[$g_j$] Geometric constraint function, feasible when $g_j\le0$
\item[$h$] Trailing-edge half-gap
\item[$J$] Aerodynamic objective, $C_L/C_D$
\item[$\Jhat$] Value claimed by a procedure for its returned design
\item[$\JO$] Objective under the metered oracle
\item[$\JX$] Objective under the out-of-loop judge (XFoil)
\item[$\Jlcb$] Pessimistic objective, $\bar C_{L,\beta}/\bar C_{D,1-\beta}$
\item[$K$] Number of quantile levels
\item[$L$] Certified lower bound on the objective
\item[$\ell$] Logarithm of the drag coefficient, $\log C_D$
\item[$m$] Number of calibration tasks on which a procedure returns a design
\item[$M$] Mach number
\item[$n$] Bernstein weights per surface component
\item[$N$] Dimension of the design vector, $N=2n+1$
\item[$P_\tau$] Distribution of tasks
\item[$q$] Quantile level
\item[$R$] Gated objective
\item[$Re$] Reynolds number based on chord
\item[$s$] Median surrogate objective
\item[$S$] Nonconformity score of a task, $\Jhat-\JX$
\item[$\shat$] Conformal margin
\item[$t$] Maximum thickness of a section
\item[$t_i$] Half-thickness weight of index $i$
\item[$t_{\min}$] Minimum thickness required by a task
\item[$T_{\min}, T_s$] Thickness floor and thickness scale
\item[$u$] Raw design vector, $u\in\mathbb{R}^{N}$
\item[$u_{\mathrm{in}}$] Input section of an improvement task
\item[$\mathcal{U}$] Design box, $[-3,3]^{N}$
\item[$x$] Chordwise station, normalised by chord
\item[$y_c, y_t$] Camber line and half-thickness distribution
\item[$y_{\mathrm{up}}, y_{\mathrm{lo}}$] Upper and lower surface ordinates
\item[$z$] Surrogate input
\end{nomlist}

\nomhead{Greek symbols}
\begin{nomlist}
\item[$\alpha$] Angle of attack [\si{\degree}]
\item[$\beta$] Quantile level of the pessimistic objective, $\beta=0.1$
\item[$\gamma$] Conformal miscoverage; coverage is $1-\gamma$
\item[$\delta_\kappa$] Reliability margin of the exact inner solve
\item[$\delta_j$] Geometric margins of the exact inner solve
\item[$\eta$] Epistemic trust threshold
\item[$\etag$] Trust gate used at test time, $\etag=2\eta$
\item[$\theta$] Policy parameters
\item[$\kappa$] Analysis confidence reported by the oracle
\item[$\kappa_0$] Confidence floor for a claimable design
\item[$\lambda_\sigma,\lambda_\kappa,\lambda_{\mathrm{geo}}$] Penalty weights of the gated objective
\item[$\lambda_c$] Weight of the reliability loss
\item[$\pi_\theta$] Amortised policy
\item[$\rho_q$] Pinball loss at quantile level $q$
\item[$\sig(\cdot)$] Logistic sigmoid
\item[$\sigma$] Epistemic spread of the surrogate ensemble
\item[$\tau$] Task: operating condition and geometric constraints
\item[$\phi(\tau)$] Task features supplied to the policy
\end{nomlist}

\nomhead{Acronyms}
\begin{nomlist}
\item[CMA-ES] Covariance matrix adaptation evolution strategy
\item[CST] Class--shape transformation
\item[CT-CST] Camber--thickness class--shape transformation
\item[CRARL] Certified, reliability-aware, amortised, risk-averse learning
\item[GELU] Gaussian error linear unit
\item[MAE] Mean absolute error
\item[MLP] Multilayer perceptron
\item[NACA] National Advisory Committee for Aeronautics
\item[RANS] Reynolds-averaged Navier--Stokes
\item[RL] Reinforcement learning
\item[RMS] Root mean square
\item[SiLU] Sigmoid linear unit
\item[SLSQP] Sequential least-squares quadratic programming
\item[TuRBO] Trust-region Bayesian optimisation
\item[UIUC] University of Illinois Urbana-Champaign airfoil database
\end{nomlist}
}

\section{Introduction} \label{sec:intro}

Aerodynamic shape optimisation is central to the design of efficient flight vehicles. A small fraction of drag reduction on a transport aircraft can translate into measurable energy and cost savings over a service life measured in decades. The same principle is applied across wind turbines, unmanned aerial systems and propulsion components, where machine-learning-assisted optimisation of low-pressure turbine profiles is a recent example \cite{meena2026lpt,ansari2026lpt}. The task remains to find the section geometry that maximises a performance measure, most often the lift-to-drag ratio, for a given set of operating conditions. The difficulty is that the geometry-to-performance map is not available in closed form as it is the solution operator of the Navier--Stokes equations. Therefore, evaluation requires computational fluid dynamics (CFD) simulations.

The computational cost of CFD simulations is substantial. A steady Reynolds-averaged Navier--Stokes (RANS) simulation of a two-dimensional airfoil can take an hour on a single processor, with costs increasing significantly for three-dimensional configurations and transonic flows. This creates a fundamental bottleneck in aerodynamic optimisation, and identifying an optimal shape may require thousands to millions of objective evaluations where each evaluation is computationally expensive. Consequently, much of the field's evolution has been driven by strategies to overcome this computational constraint.

Gradient-based optimisation, anchored by adjoint methods \cite{jameson1988,martins2022}, has dominated the field for several decades. Because a single adjoint solution yields the gradient with respect to all design variables, gradient cost is effectively independent of dimension. This makes optimisation over hundreds of shape parameters tractable \cite{skinner2018,li2022}. Three properties nevertheless limit the approach. Convergence is to a local optimum, and multimodality in transonic and multi-point problems is well documented \cite{skinner2018}. A differentiable flow solver and its adjoint are required, which is a substantial software commitment that may be unavailable for many industrial codes. Importantly, the converged design carries no quantitative statement of how far it may be relied upon.

Gradient-free and learning-based methods address the first two limitations. Reinforcement learning, in particular, treats the simulation as a source of scalar returns, so it requires no solver gradients and can search globally. It has been applied to shape optimisation \cite{viquerat2021} and to active flow control \cite{rabault2019}, and contemporary policy-gradient algorithms \cite{schulman2017,haarnoja2018,fujimoto2018} are sufficiently robust for direct application. The obstacle to wider adoption is again computational. Policy optimisation of a continuous-control problem consumes on the order of $10^{7}$ to $10^{8}$ environment interactions, whereas a single RANS solution requires minutes to hours. The interactions needed outnumber the affordable solutions by five to seven orders of magnitude, far more than hyperparameter tuning can close.

Replacing the flow solver with a learned surrogate resolves this bottleneck. A neural network trained on a corpus of flow solutions can predict the performance of a candidate shape in milliseconds, making large-scale optimisation feasible. The aerodynamics literature has developed such surrogates to a high standard, including convolutional networks predicting flow fields directly \cite{thuerey2020,sekar2019}, gradient-enhanced and multi-fidelity regressors \cite{li2019}, graph, point-cloud and domain-decomposed neural-operator models trained on the AirFRANS benchmark \cite{bonnet2022,mehta2027ddrno}, regression surrogates that replace CFD in the optimisation of drag-reducing surface microstructures \cite{patel2023herringbone}, physics-informed analysis tools such as NeuralFoil \cite{sharpe2025}, and neural parameterisations coupled to surrogate optimisation loops \cite{du2021}, with recent applications to morphing airfoils, rotor design, and field-prediction-guided reinforcement learning \cite{su2024inverse,liu2023airfoil,deep2024comprehensive}. These substitutions, however, introduce a problem of their own, which is the central motivation for the architecture proposed in this paper.

An optimiser that maximises the raw value of a surrogate is drawn towards the designs at which the surrogate errs in its favour. This issue is structural to all surrogate-driven optimisers rather than specific to a particular algorithm: even a surrogate that is unbiased at every fixed design is optimistic, on average, at the design it selects \cite{smith2006}, and the selected design tends to lie where the training data are sparse. A scalar-returning surrogate does not distinguish a well-supported prediction from an extrapolation. A related effect concerns the analysis that labels the surrogate: learned and empirical analyses report their own reliability, and an optimiser that ignores this report tends to finish where the analysis is least reliable. Within the reinforcement-learning literature, related work combines analyses of different fidelity in the learning loop \cite{bhola2023multifidelity}.

This failure mode, which may be called surrogate exploitation, motivates four requirements that a reliable optimiser must satisfy:
\begin{itemize}
\item The proposed geometry must be valid (the upper and lower surfaces do not intersect).
\item The geometry must be plausible, resembling sections that are recognisable as airfoils in terms of realisability and manufacturability, rather than configurations that achieve a favourable surrogate score without corresponding to a realisable design.
\item The optimisation must account for predictive uncertainty, both of the surrogate and of the analysis that labels it, so that it favours designs whose performance is well supported by evidence.
\item The final design must be accompanied by a quantitative statement of its reliability, providing a clear indication of what can be relied upon.
\end{itemize}

These four requirements are addressed to differing degrees by existing methods. Under conventional parameterisations, a substantial fraction of the parameter space corresponds to self-intersecting curves. Kulfan's class-shape transformation \cite{kulfan2008} represents the upper and lower surfaces as independent Bernstein expansions modulated by a class function, and belongs to a family that also includes Hicks-Henne bumps \cite{hickshenne1978}, PARSEC \cite{sobieczky1999}, and free-form deformation \cite{sederberg1986}. Masters \emph{et al.} \cite{masters2017} compare these schemes on reconstruction accuracy and design-space coverage. A defining characteristic of this model family is that both surfaces are modelled independently. As a result, non-crossing constraints must be enforced externally using projection, rejection, or penalty methods, and because the implicit feasible set changes with the number of design variables, expressiveness and feasibility remain coupled.

Generative parameterisations take a different route. Models such as BezierGAN \cite{chen2020} and conditional VAEs \cite{yonekura2021} learn a manifold of plausible shapes from a corpus, so samples are plausible by resemblance to the training data. This approach is effective at producing realistic sections, and its validity is an empirical property of the learned mapping that holds within dense regions of the training corpus. Because validity and plausibility are related yet distinct concepts, the mechanisms addressing them can be often viewed as complementary. In the present work, validity is structural, and plausibility is supplied by a corpus of real sections from which the training shapes and the starting points of every search are drawn.

The second requirement, uncertainty awareness, directly governs the ranking criterion. Risk-averse objectives \cite{rockafellar2000} weigh adverse outcomes, and in a surrogate-based setting a penalty on predictive uncertainty couples optimisation to the evidence behind each prediction. Quantile regression \cite{koenker1978}, distributional RL \cite{bellemare2017,dabney2018}, and deep ensembles \cite{lakshminarayanan2017} supply the machinery. Closely related trust regions appear in offline model-based RL, addressed by MOPO \cite{yu2020}, MOReL \cite{kidambi2020}, and conservative Q-learning \cite{kumar2020}, and are summarised in the survey by Levine \emph{et al.} \cite{levine2020}; conservative objective models \cite{trabucco2021} penalise a surrogate at its own optima when no further labels are available. When labels can be obtained, the classical alternative is infill sampling \cite{jones1998}, in which the optimum of the model is evaluated and added to its data, and the same principle underlies data aggregation in imitation learning \cite{ross2011}. The present work applies it once, before deployment, over a distribution of design tasks, so that a single surrogate is accurate at the optima of every task it will serve.

The third requirement, a quantitative reliability statement, is where the gap between classical uncertainty quantification and the needs of this problem becomes sharpest. Classical uncertainty quantification provides such statements only under distributional assumptions such as Gaussian residuals, correct model specification, and asymptotic sample sizes, which surrogate errors on a shape-optimisation problem seldom satisfy. This instead requires a guarantee that remains valid when the surrogate is inaccurate, in a finite-sample and distribution-free setting, making no claim about the accuracy or functional form of the model whose output is being qualified.

Split-conformal prediction \cite{papadopoulos2002,lei2018} provides this under exchangeability. Vovk \emph{et al.} \cite{vovk2005} and Angelopoulos and Bates \cite{angelopoulos2023} give the general treatment, and conformalised quantile regression \cite{romano2019} is a close antecedent. A design returned by an optimiser is selected because the surrogate scores it highly, and this selection breaks exchangeability with the calibration data. This effect is known as feedback covariate shift \cite{fannjiang2022}, and weighted corrections \cite{tibshirani2019} and conformal Bayesian optimisation \cite{stanton2023} address similar forms of it. Conformal methods have also reached safe planning and perception-based control \cite{lindemann2023,yang2023}, and probabilistic guarantees over distributions of problem instances have been developed for learned optimisers \cite{sambharya2024}. The application here calibrates the complete optimisation procedure over tasks, so that selection is part of the calibrated object, and scores the claim of the procedure against a solver that the optimiser never queries.

Taken together, the literature offers partial answers to each of the four requirements as they are typically addressed in isolation. A parameterisation may guarantee validity without providing a reliability statement. A surrogate may report uncertainty without a calibrated bound. A conformal certificate may be attached to a prediction without being valid for the design that an optimiser selects. No established framework addresses the engineer's need end to end on all four requirements: a surrogate-driven aerodynamic optimiser that returns a high-performing shape which is geometrically valid, robust to surrogate error, and accompanied by a quantitative statement of its reliability.

This work proposes \textbf{CRARL} (certified, reliability-aware, amortised, risk-averse learning) as an integrated answer to these requirements, each of which it addresses by a distinct mechanism (Section~\ref{sec:framework}). \emph{Certified} means a finite-sample, distribution-free lower bound on the out-of-loop solver's value, valid on average over tasks. NeuralFoil stands in for an expensive analysis so that the protocol can be repeated over hundreds of conditions, and cost is counted in oracle calls. The contributions are:
\begin{itemize}
\item A camber--thickness parameterisation whose validity holds for every parameter vector at every resolution.
\item A surrogate matched to the physics of analysis that scores the designs with log-drag quantiles, a reliability head for the analysis itself, and optimiser-in-the-loop data aggregation that removes the optimism of the surrogate at its own optima.
\item An amortised, gated proposal that returns, with one oracle call, designs of the quality that standard optimisers reach after several hundred calls.
\item A procedure-level certificate, calibrated over tasks against an out-of-loop solver, that is valid for the design the procedure selects and is available without any oracle call.
\item A comparison under a shared metered oracle and an out-of-loop judge, with pre-specified hypotheses, ablations of the main components and three training seeds.
\end{itemize}

The remainder of the paper is organised as follows. Section~\ref{sec:framework} develops the formulation, the framework, and the experimental protocol. Section~\ref{sec:results} reports the evaluation and the out-of-loop validation. Section~\ref{sec:limitations} states the limitations. Section~\ref{sec:conclusion} concludes the paper.

\begin{figure*}[tb]
    \centering
    \includegraphics[width = 0.9\textwidth, keepaspectratio]{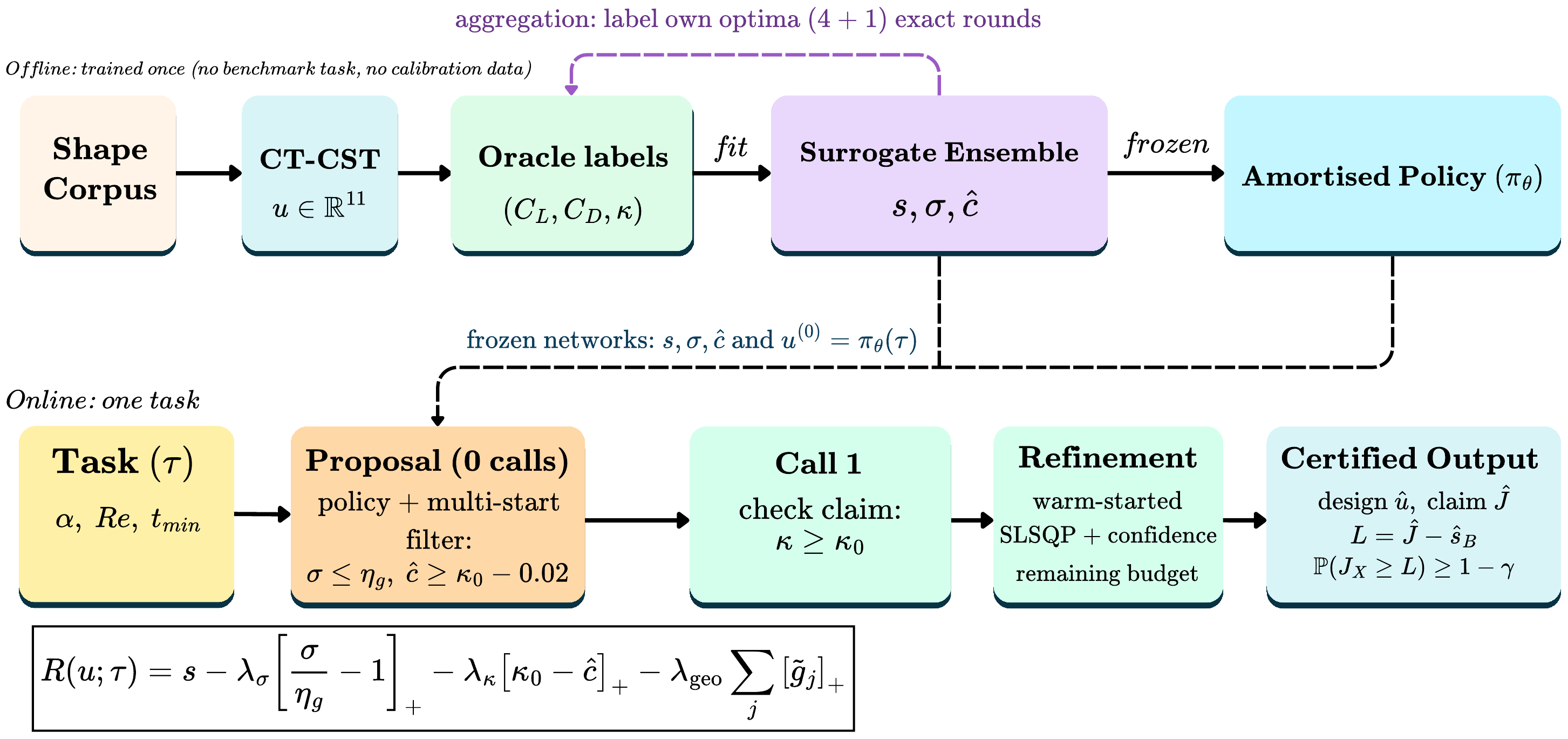}
    \caption{Overall CRARL architecture.}
    \label{fig:system}
\end{figure*}

\section{Methodology, Framework \& Experimental Protocol} \label{sec:framework}

Section~\ref{sec:formulation} states the design and surrogate problem that the framework of Figure~\ref{fig:system} solves.

\subsection{Problem formulation} \label{sec:formulation}

\paragraph{Sections and tasks}
A section is described by its upper and lower ordinates \(y_{\mathrm{up}}(x;u)\) and \(y_{\mathrm{lo}}(x;u)\), \(x\in[0,1]\), decoded from a design vector \(u\in\mathcal{U}=[-3,3]^{N}\), \(N=11\), by the map of Section~\ref{sec:ctcst}. Its maximum thickness \(t(u)\) is the largest value of \(y_{\mathrm{up}}-y_{\mathrm{lo}}\) over 201 stations, cosine-spaced to resolve the leading and trailing edges, and \(d(u,u')\) denotes the RMS difference of the ordinates of two sections over the same stations. A task is \(\tau=(\alpha,Re,t_{\min},u_{\mathrm{in}})\). In a design task \(u_{\mathrm{in}}\) is absent and \(t_{\min}\ge0\) is prescribed (\(t_{\min}=0\) meaning no thickness constraint). In an improvement task \(u_{\mathrm{in}}\) is the fitted input section, and the shape rule requires \(d(u,u_{\mathrm{in}})\le0.03\) and \(t(u)\ge0.9\,t(u_{\mathrm{in}})\), so the output remains recognisably the input section. These requirements are collected as geometric constraints \(g_j(u;\tau)\le0\). Tasks are drawn from a distribution \(P_\tau\) on \(\alpha\in[0^{\circ},10^{\circ}]\), \(Re\in[4\times10^{5},10^{7}]\) and \(t_{\min}\in\{0\}\cup[0.06,0.16]\), at \(M=0\); for a \SI{1}{\meter} chord at sea level, \(Re=8\times10^{6}\) already means \(M\approx0.34\).

\paragraph{Design problem}
Lift, drag and an analysis confidence \(\kappa\in[0,1]\) are computed by NeuralFoil (large) \cite{sharpe2025} with transition tripped at \SI{5}{\percent} chord on both surfaces, so that results do not depend on a predicted transition location, and the objective is
\begin{equation} \label{eq:objective}
J(u;\tau)=\frac{C_L(u;\tau)}{C_D(u;\tau)}.
\end{equation}
An evaluation is admissible, \(a(u;\tau)=1\), when \(\kappa>0.6\), \(C_D\ge0.004\), \(J\le400\), \(C_L\le0.11\,\alpha+1.25\) (\(\alpha\) in degrees), and not simultaneously \(C_D\le0.005\) and \(J>250\); the drag floor lies below the skin friction of a plate tripped near the leading edge, and the lift bound has the thin-airfoil slope, so these rules remove values the analysis does not support. With the confidence floor \(\kappa_0=0.90\), the feasible set and the design problem are
\begin{align}
\mathcal{F}(\tau)&=\big\{u\in\mathcal{U}:\ a=1,\ \kappa\ge\kappa_0,\ g_j\le0\big\}, \label{eq:feasible}\\
u^{\star}(\tau)&\in\operatorname*{arg\,max}_{u\in\mathcal{F}(\tau)}\,J(u;\tau). \label{eq:reformulated}
\end{align}

\paragraph{Budgeted procedures and the claim}
Each analysis is one billed call. A procedure with budget \(B\) evaluates \(u_1,\dots,u_B\), each chosen from the task and the results of the previous calls. After \(b\) calls its incumbent and claim are
\begin{equation} \label{eq:incumbent}
u^{\dagger}_b=\operatorname*{arg\,max}_{i\le b,\;u_i\in\mathcal{F}(\tau)}J(u_i;\tau),\qquad
\Jhat_b=J(u^{\dagger}_b;\tau),
\end{equation}
and the procedure abstains while none of its designs is feasible. The baselines are credited with every admissible design, that is, without the condition \(\kappa\ge\kappa_0\). The claim is examined by an out-of-loop judge, XFoil \cite{drela1989,drelagiles1987} under the same trip, whose value \(\JX(u;\tau)\) is set to \(-\infty\) when it cannot score the design (Section~\ref{sec:setup}). The framework seeks a large \(\JX(u^{\dagger}_b;\tau)\) at small \(b\), together with a bound \(L_b(\tau)\) such that
\begin{equation} \label{eq:goal}
\Prob_{\tau\sim P_\tau}\big[\JX(u^{\dagger}_b;\tau)\ge L_b(\tau)\big]\ge1-\gamma .
\end{equation}

\paragraph{Surrogate problem}
Calls are spent only after a design has been proposed on a surrogate, which costs no call. With the median objective \(s\), the ensemble spread \(\sigma\) and the predicted confidence \(\chat\) of Sections~\ref{sec:surrogate} and~\ref{sec:gated}, problem \eqref{eq:reformulated} becomes
\begin{equation} \label{eq:surproblem}
\max_{u\in\mathcal{U}}\ s(u;\tau)\quad\text{s.t.}\quad \sigma\le\etag,\ \ \chat\ge\kappa_0,\ \ g_j\le0 .
\end{equation}
The objective \(J\) is replaced by \(s\), the condition \(\kappa\ge\kappa_0\) by \(\chat\ge\kappa_0\), and the admissibility indicator, which has no useful gradient, by the trust region \(\sigma\le\etag\). The hinge-penalty form of \eqref{eq:surproblem}, the gated objective \(R\) of \eqref{eq:gated}, has the same local maximisers whenever its weights exceed the Lagrange multipliers of the constraints \cite{nocedal2006}. \(R\) needs no constraint handling, so a policy can be trained on it by gradient ascent, but it is not differentiable on the constraint boundary, where the optimum lies when a constraint is active, and a first-order method only reaches a neighbourhood of it. The final proposal therefore solves \eqref{eq:surproblem} itself with a constrained solver (Section~\ref{sec:policy}).

\subsection{Valid-by-construction geometry} \label{sec:ctcst}

Kulfan's class-shape transformation \cite{kulfan2008} writes the two surfaces independently,
\begin{equation} \label{eq:kulfan}
y_{\mathrm{up}}(x)=C(x)\sum_i a^{\mathrm{up}}_i B_i(x),\qquad
y_{\mathrm{lo}}(x)=C(x)\sum_i a^{\mathrm{lo}}_i B_i(x),
\end{equation}
with class function \(C(x)=x^{N_1}(1-x)^{N_2}\) and Bernstein basis \(B_i\). Validity, \(y_{\mathrm{up}}\ge y_{\mathrm{lo}}\), is then a condition on two independent expansions. Writing the surfaces as a camber line plus and minus a half-thickness, \(y_{\mathrm{up,lo}}=y_c\pm y_t\), as in the NACA sections \cite{abbott1959} and the camber--thickness form of CST \cite{kulfan2008}, reduces it to \(y_t(x)\ge0\), which a parameterisation of \(y_t\) can satisfy identically.

\begin{definition}[CT-CST] \label{def:ctcst}
For \(u\in\mathbb{R}^{N}\), \(N=2n+1\), let \(c_i=c_{\max}\tanh(u_i)\), \(t_i=T_s\operatorname{softplus}(u_{n+i})+T_{\min}\) for \(i=0,\dots,n-1\), and \(h=h_{\max}\sig(u_{2n})\). The surfaces are
\begin{equation} \label{eq:surfaces}
\begin{aligned}
y_{\mathrm{up}}(x)&=C(x)\textstyle\sum_i (c_i+t_i)\, B_i(x)+hx,\\
y_{\mathrm{lo}}(x)&=C(x)\textstyle\sum_i (c_i-t_i)\, B_i(x)-hx,
\end{aligned}
\end{equation}
with \(c_{\max}=0.20\), \(T_s=0.18\), \(T_{\min}=0.008\), \(h_{\max}=0.010\), \(N_1=0.5\), \(N_2=1.0\). The exponents give a round nose and a sharp trailing edge \cite{kulfan2008}, \(T_{\min}\) keeps the thickness strictly positive, \(h_{\max}\) limits the trailing-edge half-gap to \SI{1}{\percent} of chord, and on \(\mathcal{U}\) the camber weights reach \(\tanh3=0.995\) of their range.
\end{definition}

\begin{proposition}[Validity by construction] \label{prop:validity}
For every \(u\in\mathbb{R}^{N}\) and every \(n\ge1\), \(y_{\mathrm{up}}(x)>y_{\mathrm{lo}}(x)\) for all \(x\in(0,1]\), with equality at \(x=0\) only.
\end{proposition}

\begin{proof}
Subtracting the two lines of \eqref{eq:surfaces} cancels the camber:
\begin{equation} \label{eq:separation}
y_{\mathrm{up}}(x)-y_{\mathrm{lo}}(x)=2C(x)\sum_{i}t_iB_i(x)+2hx .
\end{equation}
On \((0,1)\), \(C>0\), \(B_i>0\), \(\sum_iB_i=1\) and \(t_i\ge T_{\min}\), so the right side exceeds \(2T_{\min}C(x)>0\), while at \(x=1\) it equals \(2h>0\), and \(h\ge4.7\times10^{-4}\) on \(\mathcal{U}\).
\end{proof}

Validity does not imply plausibility. It is supplied by a corpus of 2433 real sections (279 NACA four-digit profiles and 2154 UIUC geometries) fitted in CT-CST, the training shapes are drawn around these sections and uniformly in \(\mathcal{U}\), and every search starts from a corpus section or from \(u_{\mathrm{in}}\).

\subsection{Distributional surrogate} \label{sec:surrogate}

The surrogate is trained on labels of the same analysis, with the same trip, that bills and scores the designs. Its input \(z\) is the decoded weights \((c_i,t_i,h)\) of Definition~\ref{def:ctcst} together with \(\alpha\) and \(\log_{10}Re\), standardised with constants fixed after the first round. The decoded weights are bounded, so real sections with large raw parameters remain inside the training range.

Each of \(E=8\) members predicts the quantiles of \(C_L\) and of \(\ell=\log C_D\) at the levels \(q_k\in\{0.1,0.25,0.5,0.75,0.9\}\), \(K=5\). The pinball loss \(\rho_q(e)=\max\{qe,(q-1)e\}\) has the conditional \(q\)-quantile as its minimiser \cite{koenker1978}, and crossing quantiles are excluded by the output head
\begin{equation} \label{eq:monotone}
\hat q_1=b,\qquad \hat q_k=b+\sum_{j=2}^{k}\operatorname{softplus}(\iota_j),\quad k\ge2,
\end{equation}
with unconstrained network outputs \(b\) and \(\iota_j\). The members, which differ only by their initialisation, are trained on
\begin{equation} \label{eq:surloss}
\mathcal{L}_{\mathrm{sur}}=\frac{1}{2EK|\mathcal{B}|}\sum_{e,i,k}
\Big[\rho_{q_k}\big(y^{L}_i-\hat q^{L}_{e,k}\big)+\rho_{q_k}\big(y^{\ell}_i-\hat q^{\ell}_{e,k}\big)\Big]
+\lambda_c\mathcal{L}_{\mathrm{rel}},
\end{equation}
over the valid labels \(i\) of a batch \(\mathcal{B}\) (in standardised units), where \(\mathcal{L}_{\mathrm{rel}}\) is the reliability loss \eqref{eq:chat} and \(\lambda_c=0.2\). The median objective averages lift over the members and drag in log space,
\begin{equation} \label{eq:median}
s(u;\tau)=\frac{\frac1E\sum_e\hat q^{L}_{e,0.5}}{\exp\big(\frac1E\sum_e\hat q^{\ell}_{e,0.5}\big)},
\end{equation}
so the predicted drag is positive for every input.

\begin{proposition}[Quantiles under increasing maps] \label{prop:equivariance}
If \(g\) is continuous and strictly increasing and \(Q\) is a \(q\)-quantile of \(Y\), then \(g(Q)\) is a \(q\)-quantile of \(g(Y)\).
\end{proposition}

\begin{proof}
\(\{Y\le Q\}=\{g(Y)\le g(Q)\}\) and \(\{Y\ge Q\}=\{g(Y)\ge g(Q)\}\), so both defining inequalities carry over.
\end{proof}

With \(g=\exp\), the exponential of a predicted quantile of \(\log C_D\) is the same quantile of \(C_D\). The log target also makes the error of the objective uniform since \(\log J=\log C_L-\ell\), an error \(\delta\) in \(\ell\) gives
\begin{equation} \label{eq:logerror}
\Delta J/J=e^{-\delta}-1\approx-\delta
\end{equation}
at every design, whereas an error \(\delta_D\) in linear drag gives \(\Delta J/J\approx-\delta_D/C_D\), which grows at the low-drag designs an optimiser seeks. The analysis is deterministic, so the quantile spread reflects fitting error rather than noise, so the method relies on the median and on the member disagreement
\begin{equation} \label{eq:sigma}
\sigma(u;\tau)=\operatorname{sd}_{e}\big[\hat q^{\ell}_{e,0.5}(z)\big].
\end{equation}
To first order \(\sigma\) is the relative standard deviation of the members' drag, a dimensionless quantity, so one threshold applies across conditions where \(C_D\) varies by an order of magnitude. The threshold \(\eta\) is the 0.9-quantile of \(\sigma\) over a held-out pool containing, in equal numbers, admissible designs from the training distribution and fresh optima of the final surrogate, and the test-time gate is \(\etag=2\eta\), a factor checked in Section~\ref{sec:res-select}, where the gate passes \SI{79}{\percent} of admissible designs and no inadmissible one. No benchmark task enters this pool.

\subsection{Reliability head and gated objective} \label{sec:gated}

A small network \(r_\psi\) on the same input predicts the analysis confidence,
\begin{equation} \label{eq:chat}
\chat=\sig\big(r_\psi(z)\big),\quad
\mathcal{L}_{\mathrm{rel}}=-\frac{1}{|\mathcal{B}|}\sum_{i}\big[\kappa_i\log\chat_i+(1-\kappa_i)\log(1-\chat_i)\big],
\end{equation}
summed over all labels of the batch, valid or not, since the labels of low confidence are the informative ones. The loss is minimised by \(\chat(z)=\Ecal[\kappa\mid z]\), which equals \(\kappa(z)\) for a deterministic analysis. \(\chat\) is used as a differentiable constraint during the proposal and never for a claim, since the true \(\kappa\) is known after a call.

All first-order steps and the policy maximise the gated objective
\begin{equation} \label{eq:gated}
R=s-\lambda_\sigma\big[\sigma/\etag-1\big]_+-\lambda_\kappa\big[\kappa_0-\chat\big]_+-\lambda_{\mathrm{geo}}\textstyle\sum_j[\tilde g_j]_+ ,
\end{equation}
with \([\cdot]_+=\max\{\cdot,0\}\), \((\lambda_\sigma,\lambda_\kappa,\lambda_{\mathrm{geo}})=(100,1000,1000)\) in units of \(C_L/C_D\), and \(\tilde g_j\) the geometric constraints in relative form (for instance \(\tilde g=((1+\epsilon_t)t_{\min}-t)/t_{\min}\), \(\epsilon_t=0.01\)), computed differentiably from \eqref{eq:surfaces}. Inside the feasible set of \eqref{eq:surproblem}, \(R=s\). After an ascent a candidate is kept only if \(\sigma\le\etag\), \(\chat\ge\kappa_0-0.02\) and every geometric constraint holds on the actual coordinates.

\subsection{Optimiser-in-the-loop aggregation} \label{sec:aggregation}

\begin{proposition}[Optimism at the selected design] \label{prop:optimism}
Let \(\hat f=f+\varepsilon\), \(u^{\star}\in\arg\max f\) and \(\hat u\in\arg\max\hat f\). Then \(\hat f(\hat u)-f(\hat u)\ge\varepsilon(u^{\star})\), and if \(\Ecal[\varepsilon(u^{\star})]=0\) over the randomness of training, \(\Ecal[\hat f(\hat u)-f(\hat u)]\ge0\).
\end{proposition}

\begin{proof}
\(\hat f(\hat u)\ge\hat f(u^{\star})=f(u^{\star})+\varepsilon(u^{\star})\ge f(\hat u)+\varepsilon(u^{\star})\); take expectations.
\end{proof}

A surrogate that is unbiased at every fixed design is therefore optimistic at its own optimum \cite{smith2006}, and the training data are aggregated where the optimiser goes. Round~0 labels \num{60000} shapes at six random conditions each. In each of four further rounds, \num{6000} tasks are drawn from three families (design, design with a minimum thickness, improvement under the shape rule) in proportions \(0.5:0.25:0.25\), for each task a corpus start is ascended on \(R\) of the current surrogate \(f^{(r-1)}\) for 150 steps, and
\begin{equation} \label{eq:aggr}
\mathcal{D}_r=\mathcal{D}_{r-1}\cup\big\{\text{labels of }\mathcal{U}_r\text{ at }\tau\text{ and two nearby conditions}\big\},
\end{equation}
where \(\mathcal{U}_r\) holds, per task, the final design, the iterates after 40 and 90 steps, and a perturbed copy of the final design. Training continues on \(\mathcal{D}_r\). Round~1 omits the confidence term so that the region of low confidence is labelled, and a fifth round labels the optima of the exact solve \eqref{eq:exact}, which is what proposes at test time. The admissible fraction and the optimism \(s^{(r-1)}-J\) of each round's optima are recorded before those labels are used, so they are out of sample. The procedure follows infill sampling \cite{jones1998} and data aggregation \cite{ross2011}, no convergence is claimed, and the outcome is measured in Section~\ref{sec:res-surrogate}.

\subsection{Amortised policy and exact inner solve} \label{sec:policy}

The policy acts once per task: the state is the task, the action is a design and the reward is \(R\). It maps three task features, standardised over the training tasks (\(t_{\min}=0\mapsto-1\), \(0.16\mapsto1\)), to a design in \(\mathcal{U}\),
\begin{equation} \label{eq:policy}
\begin{aligned}
\phi(\tau)&=\Big(\frac{\alpha-5}{3},\;\frac{\log_{10}Re-6.3}{0.4},\;\frac{t_{\min}-0.08}{0.08}\Big),\\
\pi_\theta(\tau)&=3\tanh\!\big(\mathrm{net}_\theta(\phi(\tau))/3\big).
\end{aligned}
\end{equation}
Because \(R\) is a differentiable function of the design, the policy is trained by the pathwise (deterministic) policy gradient \cite{silver2014},
\begin{equation} \label{eq:policyobj}
\max_{\theta}\;\Ecal_{\tau}\big[R(\pi_\theta(\tau);\tau)\big],\qquad
\nabla_\theta=\Ecal_\tau\big[\nabla_\theta\pi_\theta(\tau)^{\top}\,\nabla_u R\big],
\end{equation}
the one-step case of the actor update of deterministic actor-critic methods \cite{fujimoto2018}, with the frozen surrogate in place of the critic. The policy is thus an amortised optimiser \cite{amos2023}, and its training uses no oracle call. It is first distilled, by least squares, onto the best filtered design of eight ascents for each of 1500 random tasks, and then fine-tuned on \eqref{eq:policyobj}, which removes the averaging that regression produces between neighbouring tasks with different local optima.

At test time the policy design is polished by ten Adam steps on \(R\), 64 starts (corpus sections, blends and uniform draws) are ascended for 150 steps, and the best four filtered candidates that are at least 0.3 apart in \(\mathcal{U}\) are retained. Each is refined by solving
\begin{equation} \label{eq:exact}
\begin{aligned}
\max_{u\in\mathcal{U}}\;\; & s(u;\tau)\\
\text{s.t.}\;\; & \sigma\le\etag,\qquad \chat\ge\kappa_0+\delta_\kappa,\qquad g_j\le-\delta_j,
\end{aligned}
\end{equation}
with SLSQP \cite{kraft1988}, exact gradients by automatic differentiation and double precision. Small geometric margins \(\delta_j\) (0.3\,\% of \(t_{\min}\), 2\,\% of the RMS bound) cover the difference between the differentiable geometry and the actual coordinates. The reliability margin \(\delta_\kappa\) covers the error of \(\chat\) at the optimum. It is set once per task family, without any benchmark task, as the smallest value in \(\{0.005,0.010,\dots,0.030,0.040,0.050\}\) for which at least \SI{98}{\percent} of the first proposals at 300 fresh tasks are feasible, which gives 0.010, 0.010 and 0.015 for the three families. Candidates are ordered with the exact solutions first, then by \(s\), so attempts five to eight use first-order candidates.

\subsection{Refinement and strict accounting} \label{sec:refine}
\begin{figure*}[tb]
\centering
\includegraphics[width=0.78\textwidth]{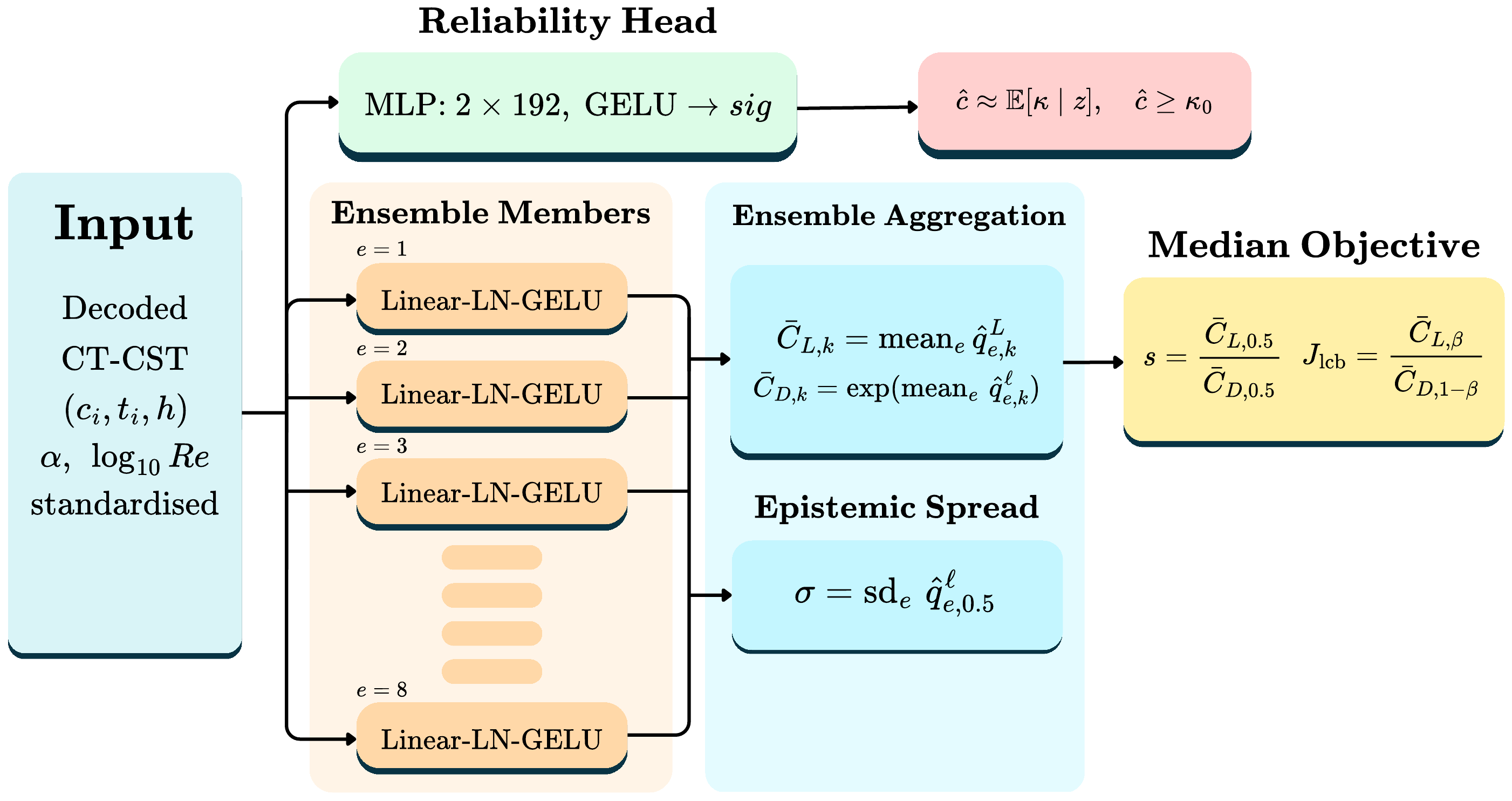}
\caption{Quantile surrogate ensemble with reliability head.}
\label{fig:surrogate_arch}
\end{figure*}
Call~1 evaluates the first candidate. If it is not in \(\mathcal{F}(\tau)\), the next candidate is evaluated, up to eight, and each attempt is billed. From the first feasible design on, the remaining budget is spent on \eqref{eq:reformulated} itself by SLSQP with the confidence constraint \(\kappa\ge\kappa_0\), the same optimiser as the strongest baseline. It starts at the incumbent, uses forward-difference gradients with a step of \(10^{-3}\) of the box width and at most 60 iterations per start, and restarts from the incumbent perturbed by \(\mathcal{N}(0,0.05^2I)\). The back-end was fixed before any benchmark run; a trust-region model-management back-end \cite{alexandrov1998} is reported as an ablation.

\subsection{Reliability certificate} \label{sec:conformal}

A split-conformal bound calibrated on individual designs holds for a design exchangeable with the calibration designs, and a design selected by an optimiser using the same surrogate is not such a draw \cite{fannjiang2022}. The task remains exchangeable under selection, so the complete procedure is calibrated over tasks. A procedure \(\mathcal{A}\) comprises everything fixed before calibration: the networks, \(\eta\), the margins, the hyperparameters, the back-end, the budget \(B\), the judge protocol and the rule that derives the random seed from the task. On a task it either abstains or returns a design \(\hat u\) with claim \(\Jhat\), and its score is
\begin{equation} \label{eq:score}
S(\tau)=\Jhat-\JX(\hat u;\tau),
\end{equation}
which is \(+\infty\) when the judge cannot score \(\hat u\).

\begin{proposition}[Procedure-level coverage] \label{prop:procedure}
Let \(\tau_1,\dots,\tau_{n_c+1}\) be i.i.d.\ from \(P_\tau\) and \(\mathcal{A}\) fixed independently of them. Let \(m\) be the number of calibration tasks on which \(\mathcal{A}\) does not abstain, \(S_{(1)}\le\dots\le S_{(m)}\) their ordered scores, \(k=\lceil(1-\gamma)(m+1)\rceil\), and
\begin{equation} \label{eq:shat}
\shat=S_{(k)}\ \ (k\le m),\qquad \shat=+\infty\ \ (k>m).
\end{equation}
Then, conditionally on \(\mathcal{A}\) not abstaining on \(\tau_{n_c+1}\), \(\Prob\big[\JX(\hat u;\tau_{n_c+1})\ge\Jhat-\shat\big]\ge1-\gamma\).
\end{proposition}

\begin{proof}
Abstention and score are functions of a single task, so conditionally on the abstention pattern the \(m+1\) scores of the non-abstaining tasks are exchangeable. For \(k\le m\), \(S_{m+1}>\shat\) requires at least \(k\) of the other scores to be strictly smaller than \(S_{m+1}\), which holds for at most \(m+1-k\) of the \(m+1\) positions, ties and infinite values included. Hence \(\Prob[S_{m+1}>\shat]\le(m+1-k)/(m+1)\le\gamma\).
\end{proof}

The certified bound is \(L=\Jhat-\shat\). The proposition is split-conformal prediction \cite{vovk2005,lei2018} applied to the map from a task to the outcome of the optimiser; what is new is the object that is calibrated. The guarantee is marginal over calibration and test tasks, not a statement for one condition. Unjudgeable outputs enter with \(S=+\infty\), so if more than a fraction \(\gamma\) of them are unjudgeable the certificate is vacuous rather than optimistic. Each budget is a different procedure with its own \(\shat_B\), and with no call at all the claim is \(s(\hat u;\tau)\) and the proposition still applies. For a continuous score the coverage conditional on the calibration set follows \(\mathrm{Beta}(k,m+1-k)\) \cite{vovk2012}; for \(m=100\) and \(\gamma=0.1\) its mean is 0.901 and its 5th and 95th percentiles are about 0.85 and 0.945.

\subsection{Deployment, architectures and staged construction} \label{sec:deploy}

\paragraph{Generation and improvement}
A design task is served by the policy, the multi-start ascent and \eqref{eq:exact}. In an improvement task, sixteen starts at and around \(u_{\mathrm{in}}\) are ascended on \(R\) for 250 steps inside the box \(u_{\mathrm{in}}\pm1.5\); a design that leaves the shape rule is moved back along the segment towards \(u_{\mathrm{in}}\) until it satisfies it, and \eqref{eq:exact} is applied with the shape rule as a further constraint. Both modes read the same frozen networks, and the certificate of each mode is calibrated on tasks of that mode.

\begin{figure*}[tb]
\centering
\includegraphics[width=0.9\textwidth]{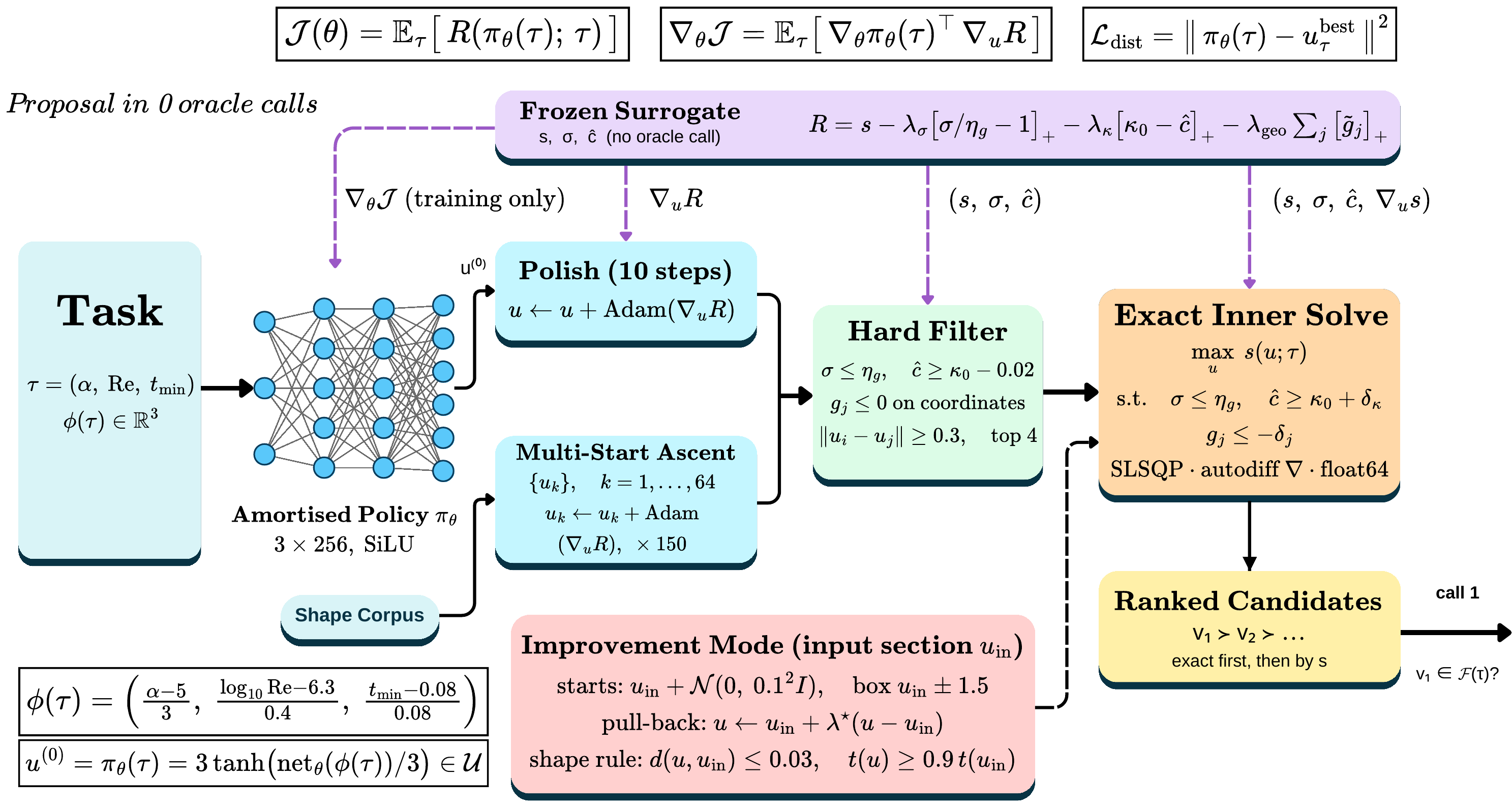}
\caption{Amortised policy and test-time proposal.}
\label{fig:policy}
\end{figure*}

\paragraph{Network architectures}
Each ensemble member lifts \(z\) to width 256 (Linear, LayerNorm, GELU), applies four pre-norm residual blocks and emits \(2K\) outputs, which \eqref{eq:monotone} turns into the quantiles of \(C_L\) and \(\log C_D\) (Figure~\ref{fig:surrogate_arch}); the reliability head is an MLP with two hidden layers of 192 GELU units. The policy is an MLP with three hidden layers of 256 SiLU units, a smooth activation because the gradient of \eqref{eq:policyobj} passes through it (Figure~\ref{fig:policy}).

\paragraph{Staged construction}
Proposition~\ref{prop:procedure} requires the procedure to be fixed before calibration and no calibration task to be training data, so the construction of Algorithm~\ref{alg:train} is a correctness requirement. Stages~1 and~2 use no benchmark task, and everything they produce is frozen before calibration. Each stage ends with an acceptance gate, and a model that misses one is refused by every benchmark run. The only exception is the model trained without aggregation, which fails G2 by design and is evaluated as an ablation. G1 requires a held-out error of \(s\) of at most 0.8 in \(C_L/C_D\), a rank correlation of at least 0.999 and an error of \(\chat\) of at most 0.03. G2 requires that at least \SI{80}{\percent} of fresh global starts pass the filter and that, among those, at least \SI{95}{\percent} are admissible, \SI{85}{\percent} reach \(\kappa\ge\kappa_0\), the 90th percentile of the optimism is at most 0.5 and its median absolute value at most 0.3. G3 requires the policy to reproduce the 64-start proposal to within \SI{0.5}{\percent} and the first design to be claimable on 200 fresh tasks, with an upper \SI{95}{\percent} Clopper--Pearson bound on the rate of at least 0.97 and an observed rate of at least 0.95 (a plain threshold of 0.97 on 200 tasks would fail a method whose true rate is 0.975 about one time in four).

\begin{algorithm}[tb]
\caption{CRARL staged construction and use.}
\label{alg:train}
\begin{algorithmic}[1]
\State \textbf{Stage 1.} Label \(\mathcal{D}_0\); fit \eqref{eq:surloss}; freeze standardisation.
\State \hspace{\algorithmicindent} \textbf{for} \(r=1\) \textbf{to} 4: ascend \(R\) on random tasks; record optimism; build \(\mathcal{D}_r\) \eqref{eq:aggr}; continue training.
\State \hspace{\algorithmicindent} Round 5: label optima of \eqref{eq:exact}; continue training.
\State \hspace{\algorithmicindent} Set \(\eta\) and \(\delta_\kappa\); check G1, G2; freeze.
\State \textbf{Stage 2.} Distil \(\pi_\theta\); fine-tune on \eqref{eq:policyobj}; check G3; freeze.
\State \textbf{Use.} Propose by \eqref{eq:policy} and \eqref{eq:exact}; evaluate in order until feasible; refine to budget \(B\).
\State \textbf{Certify.} Run on calibration tasks; judge with XFoil; set \(\shat_B\) by \eqref{eq:shat}; freeze; run test tasks.
\end{algorithmic}
\end{algorithm}

\subsection{Experimental protocol} \label{sec:setup}

Every method reaches the analysis through one metering layer that counts calls, returns cached results for identical coordinates and stops responding once the budget is spent. The admissibility rule and the geometric constraints are applied by the meter to every method alike, so that no method is rewarded for answers the analysis itself does not support. Every returned design is re-scored with XFoil at \(n_{\mathrm{crit}}=9\), the usual value for an average wind tunnel, under the same trip. Each design is solved from a reset boundary layer along three incidence paths; \(\JX\) is the median of the paths that agree within \SI{2}{\percent}, provided at least two agree and the values at \(\alpha\pm0.5^{\circ}\) are consistent with it, and \(-\infty\) otherwise, so that a value is accepted only when independent solutions agree. XFoil is never queried by any optimiser, but NeuralFoil was trained to reproduce XFoil, so agreement indicates the absence of oracle-specific exploitation rather than physical confirmation. On the 105 AirFRANS test inputs both rate the lift-to-drag ratio above RANS \cite{bonnet2022} (medians \SI{5.1}{\percent} and \SI{8.8}{\percent}, correlation 0.987), so they rank sections as RANS does but rate them higher. The training labels were checked to equal the values billed by the meter for the same designs.

Table~\ref{tab:bench} lists the benchmarks and Table~\ref{tab:setup} the configuration, including the network sizes, all fixed before calibration without any benchmark task. The 200 conditions are drawn once from a fixed seed, uniformly in \(\alpha\) and log-uniformly in \(Re\). Even indices calibrate and odd indices test, for every method and budget. The AirFRANS benchmark uses the 105 test sections of AirFRANS \cite{bonnet2022} with \(\alpha\in[0^{\circ},10^{\circ}]\) (530 with the training split). None is in the corpus or was used in training, although AirFRANS draws on NACA families the corpus also contains, so 10 lie within 0.001 chord of a corpus section. CRARL uses the model trained with seed 42 throughout. The baselines are SLSQP with finite-difference gradients and the confidence constraint (SLSQP~+~conf.) \cite{kraft1988}, TuRBO \cite{eriksson2019}, CMA-ES \cite{hansen2001} and random search. SLSQP~+~conf.\ starts from NACA~0012 and, as for a black-box solver, pays \(N+1=12\) calls per gradient, so 564 calls allow about 47 iterations. TuRBO is limited to \num{2000} calls, since its exact Gaussian process grows with the number of observations. On the AirFRANS benchmark, the local variants of these methods, a robust SLSQP and IPOPT \cite{waechter2006} through AeroSandbox \cite{sharpe2021} are added. A design of CRARL can be claimed only if \(\kappa\ge\kappa_0\), whereas every baseline is credited with any design the meter admits (\(\kappa>0.6\)), so under the oracle the accounting favours the baselines. All baseline records were produced under the same meter and judge before the present method was run. Seven hypotheses were fixed in the evaluation code before the benchmark runs (internal commit a96d554), with thresholds below the values of a smaller proof-of-concept run of the same method, and are reported as met or failed in Section~\ref{sec:res-hyp}. Two acceptance criteria were changed after the verification run and before the production runs. G2 is evaluated on the fresh optima that pass the filter, with a floor on the yield, and the claimability part of G3 became the one-sided test above. Both changes are recorded because they were made after a result was seen. The budgets 64, 164 and 564 are 64 calls plus 0, 100 and 500 further calls.

\begin{table}[tb]
\centering
\caption{Benchmarks and run seeds.}
\label{tab:bench}
\small
\setlength{\tabcolsep}{3pt}
\begin{tabular}{@{}llcc@{}}
\toprule
Benchmark & Tasks & Seeds & \(B_{\max}\) \\
\midrule
Single condition & \(\alpha=4^{\circ}\), \(Re=3\times10^{6}\) & 5 & \(10^{4}\) \\
17 conditions & \(\alpha\in[0,10]^{\circ}\), & 3 & \num{5000} \\
 & \(Re\in[5\times10^{5},8\times10^{6}]\) & & \\
200 conditions & \(\alpha\in[2,8]^{\circ}\), & 1 & 564 \\
 & \(Re\in[10^{6},5\times10^{6}]\) & & \\
Thickness-constrained & 200 conditions with & 1 & 564 \\
 & \(t_{\min}\sim\mathcal{U}[0.08,0.14]\) & & \\
AirFRANS improvement & 105 test sections, & 1 & 500 \\
 & shape rule & & \\
\bottomrule
\end{tabular}
\end{table}

\begin{table}[tb]
\centering
\caption{Experimental configuration.}
\label{tab:setup}
\small
\begin{tabular}{@{}ll@{}}
\toprule
Design dimension $N$ & 11 ($n=5$) \\
Oracle & NeuralFoil (large), trip 5\% \\
Judge & XFoil, $n_{\mathrm{crit}}=9$, trip 5\% \\
Training labels & \num{660000} \\
Aggregation & 4 $\times$ \num{6000} tasks, 1 $\times$ \num{2000} exact \\
Surrogate & 8 $\times$ (width 256, 4 blocks) \\
Reliability head & 2 $\times$ 192 \\
Policy & 3 $\times$ 256 \\
Parameters & \num{4.34e6} (surrogate), \num{1.35e5} (policy) \\
$\kappa_0$, $\eta$, $\etag$ & 0.90, 0.00416, 0.00832 \\
$\lambda_\sigma,\lambda_\kappa,\lambda_{\mathrm{geo}}$ & 100, 1000, 1000 \\
Ascent / polish (Adam) & 150 at 0.05 / 10 at 0.02 \\
$\delta_\kappa$ & 0.010, 0.010, 0.015 \\
Default $\gamma$; seeds & 0.10; 42, 137, 271 \\
\bottomrule
\end{tabular}
\end{table}

\section{Results and Discussion} \label{sec:results}

Unless stated otherwise, results are for the model trained with seed 42 on the 100 test conditions of the 200-condition benchmark. Comparisons are given as wins\,/\,losses of CRARL over conditions, with the median ratio in parentheses. A design that cannot be claimed or scored counts as a loss, and a condition on which neither design can be scored is left out, so some comparisons sum to 99. Significance is from a two-sided sign test.

\subsection{Validation} \label{sec:res-validation}

\subsubsection{Verification of the formal claims} \label{sec:res-verify}

\begin{figure*}[tb]
    \centering
    \begin{subfigure}[b]{0.30\textwidth}
        \centering
        \includegraphics[width=\textwidth, height=0.95\textwidth]{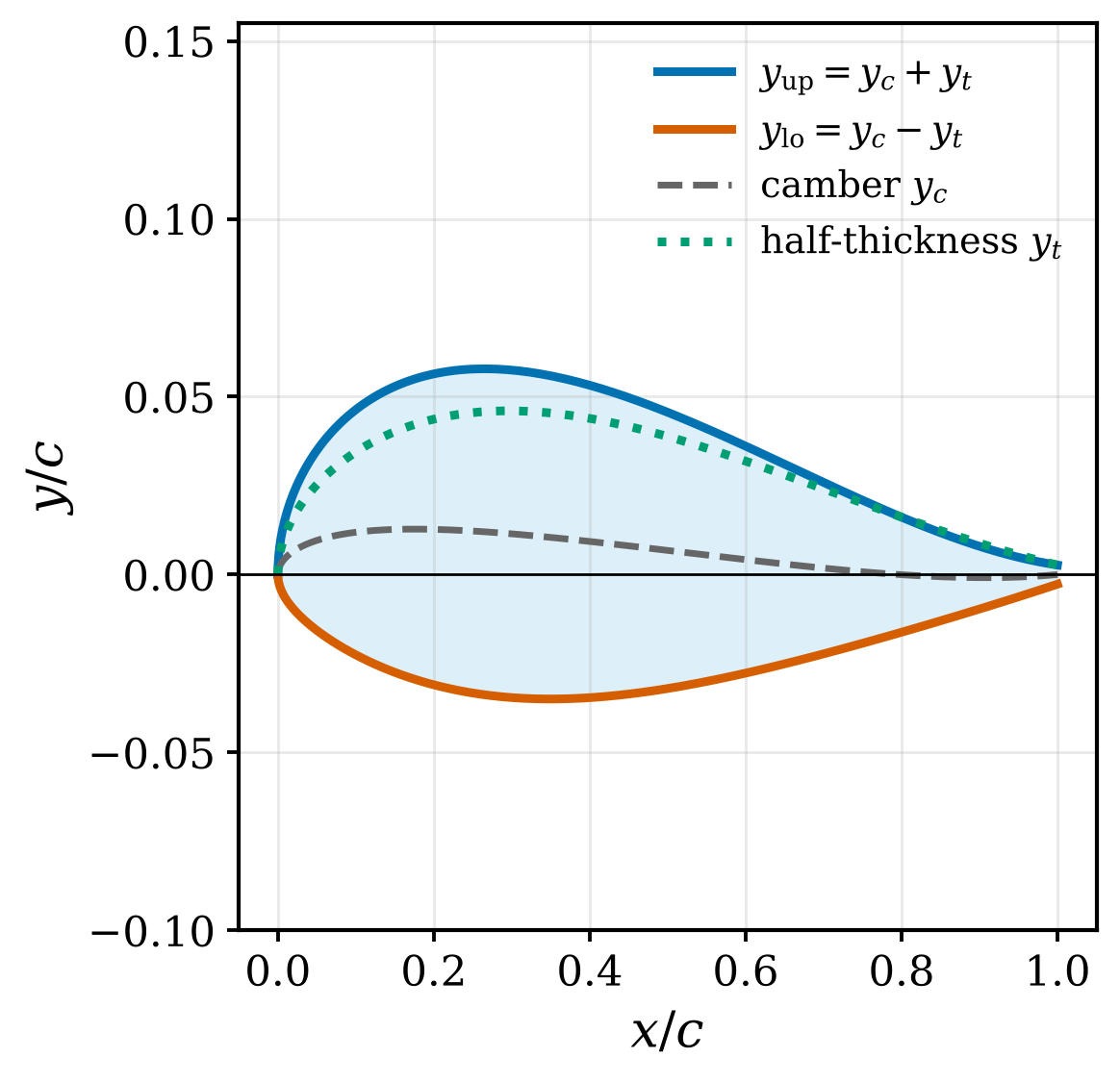}
        \caption{}
        \label{fig:ctcst_a}
    \end{subfigure}
    \hfill
    \begin{subfigure}[b]{0.30\textwidth}
        \centering
        \includegraphics[width=\textwidth, height=0.95\textwidth]{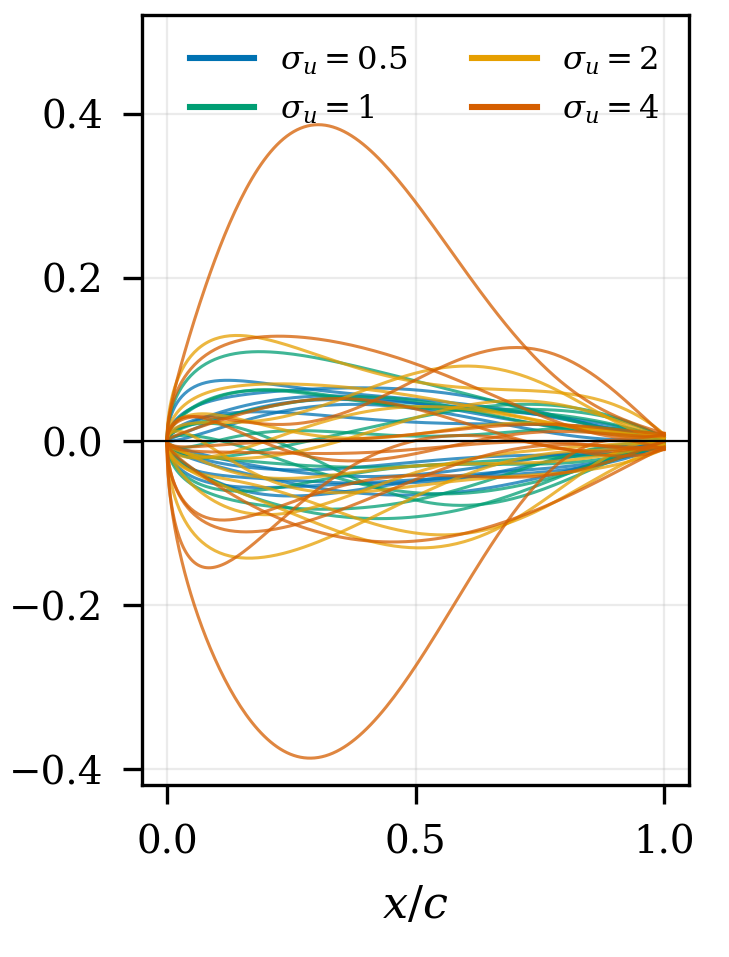}
        \caption{}
        \label{fig:ctcst_b}
    \end{subfigure}
    \hfill
    \begin{subfigure}[b]{0.30\textwidth}
        \centering
        \includegraphics[width=\textwidth, height=0.95\textwidth]{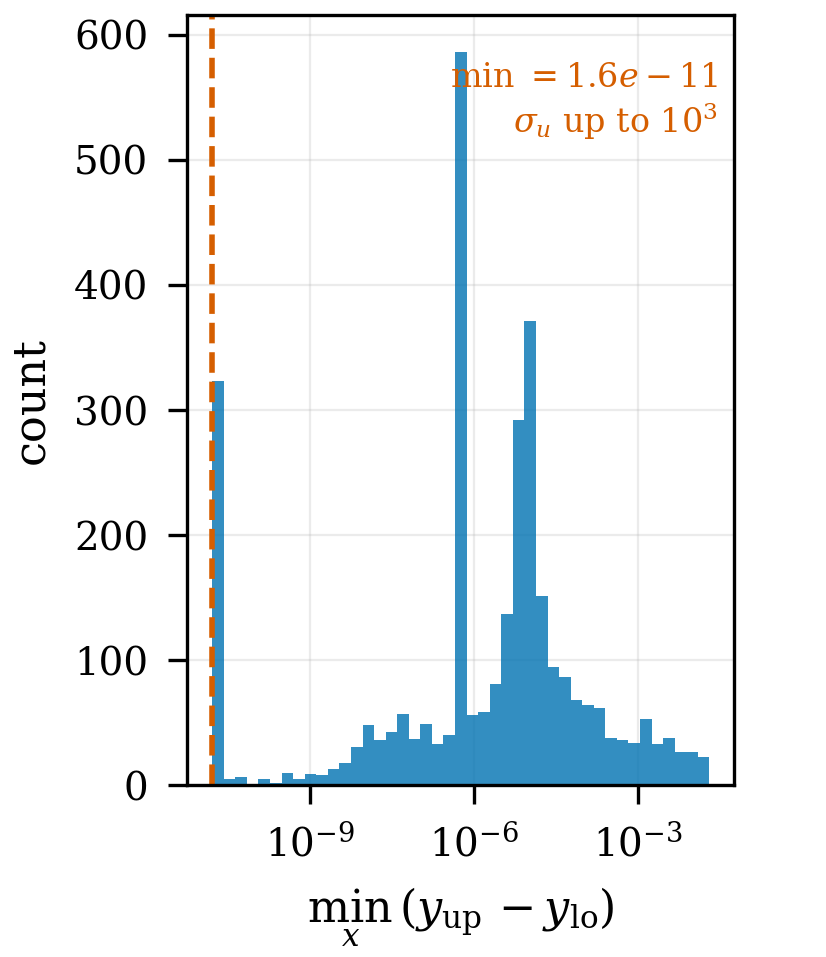}
        \caption{}
        \label{fig:ctcst_c}
    \end{subfigure}
    \caption{CT-CST parameterisation. (a)~Validity condition. (b)~Sections from random parameter vectors. (c)~Minimum thickness gap.}
    \label{fig:ctcst}
\end{figure*}

Proposition~\ref{prop:validity} was tested on \num{48096} parameter vectors across six resolutions, and none produced a self-intersecting section (Figure~\ref{fig:ctcst}). Table~\ref{tab:validity} repeats the test for four common parameterisations sampled over the same scales (range: largest convex-hull area of the (thickness, camber) points, \(\times10^{-3}\); PARSEC at the seven scales only). They produce invalid sections in \SI{21}{\percent} to \SI{83}{\percent} of draws, whereas CT-CST produces none in \num{2100000} draws and still covers about half of their thickness--camber range.

\begin{table}[tb]
\centering
\caption{Validity and attainable range by parameterisation.}
\label{tab:validity}
\small
\setlength{\tabcolsep}{3pt}
\begin{tabular}{@{}lcccc@{}}
\toprule
Parameterisation & Draws & Invalid & Airfoil-shaped & Range \\
\midrule
CT-CST (this work) & \num{2100000} & $\mathbf{0.000}$ & 0.796 & 20.0 \\
Hicks-Henne~\cite{hickshenne1978} & \num{2100000} & 0.206 & 0.767 & 38.0 \\
Kulfan CST~\cite{kulfan2008} & \num{2100000} & 0.528 & 0.285 & 36.8 \\
PARSEC~\cite{sobieczky1999} & \num{350000} & 0.708 & 0.173 & 38.8 \\
Cubic B-spline~\cite{piegl1997} & \num{2100000} & 0.831 & 0.150 & 35.8 \\
\bottomrule
\end{tabular}
\end{table}

The optimism of Proposition~\ref{prop:optimism} shows in the first aggregation round, where the oracle refuses 29 to \SI{30}{\percent} of the optima of the round-0 surrogate, while the optima it admits are under-predicted (below). Proposition~\ref{prop:procedure} is tested in Sections~\ref{sec:res-cal} and~\ref{sec:res-select}.

\begin{figure*}[tb]
    \centering
    \begin{subfigure}[b]{0.29\textwidth}
        \centering
        \includegraphics[width=\textwidth, height=0.8\textwidth]{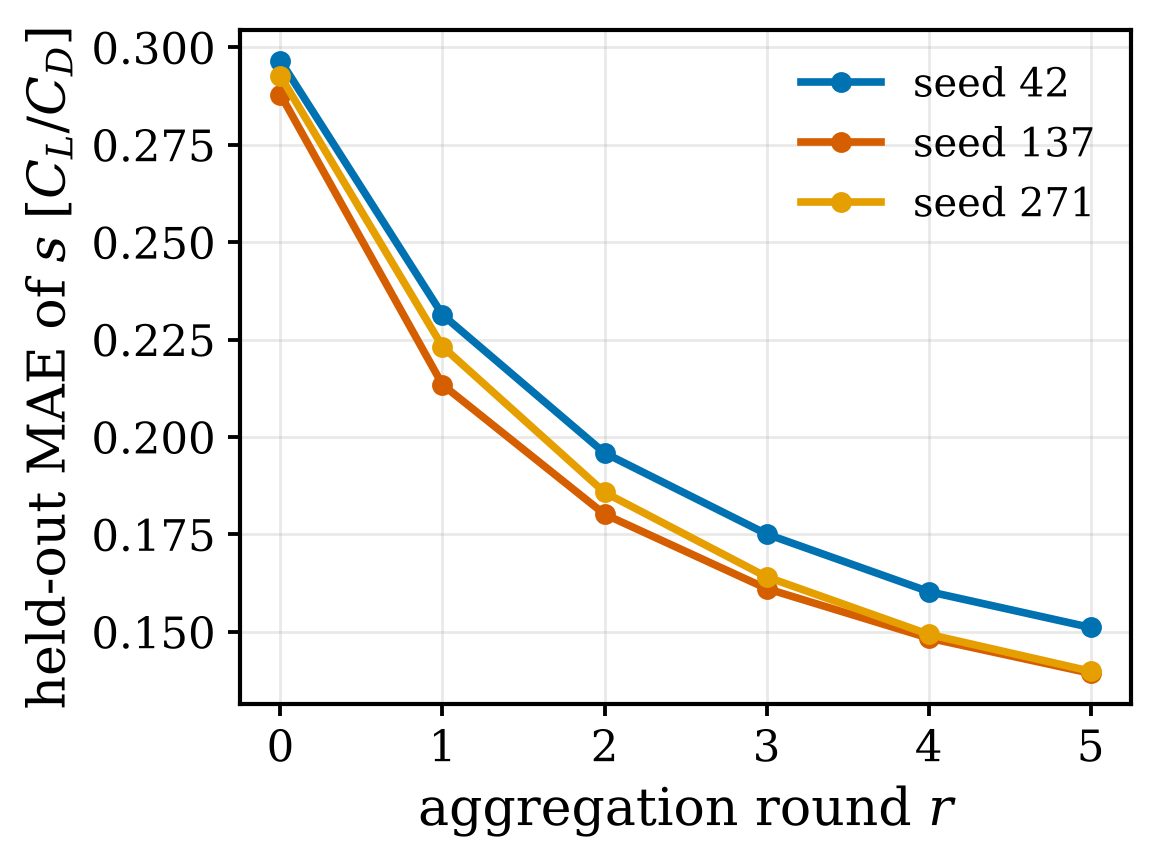}
        \caption{}
        \label{fig:training_a}
    \end{subfigure}
    \hfill
    \begin{subfigure}[b]{0.29\textwidth}
        \centering
        \includegraphics[width=\textwidth, height=0.8\textwidth]{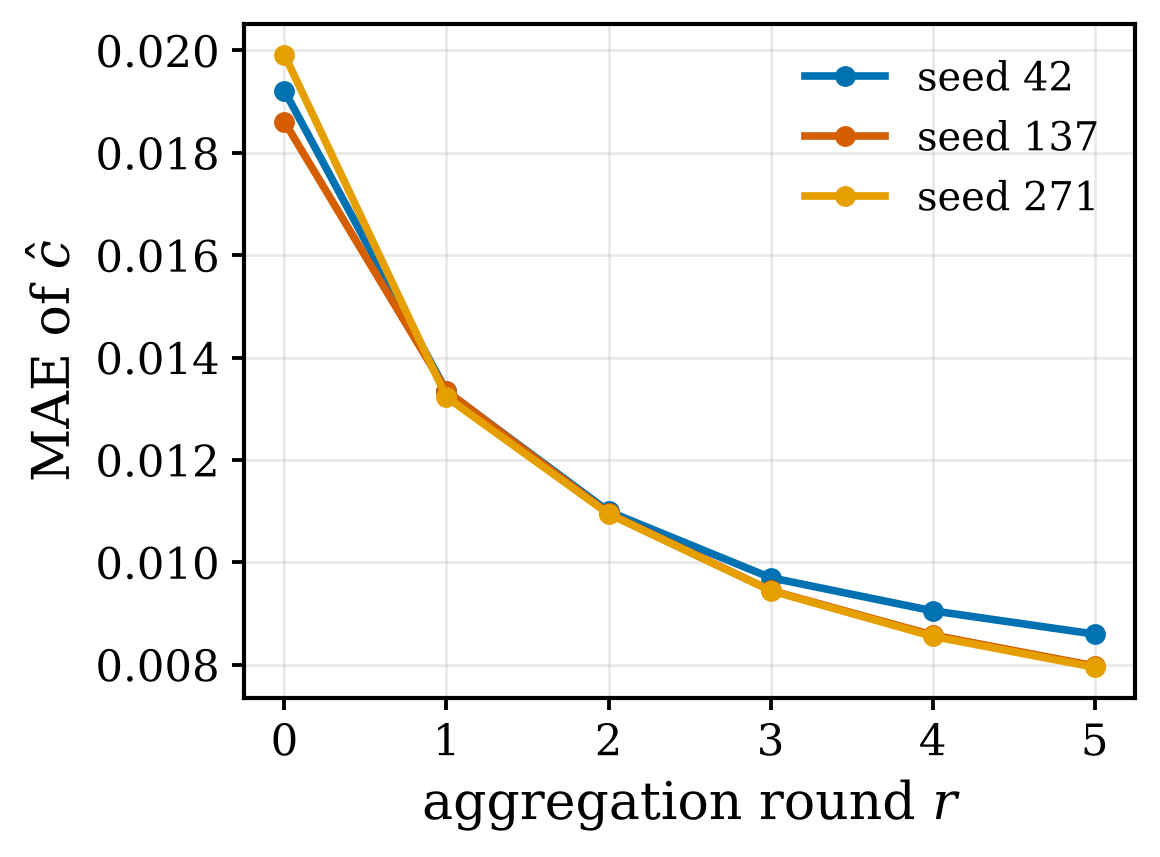}
        \caption{}
        \label{fig:training_b}
    \end{subfigure}
    \hfill
    \begin{subfigure}[b]{0.29\textwidth}
        \centering
        \includegraphics[width=\textwidth, height=0.8\textwidth]{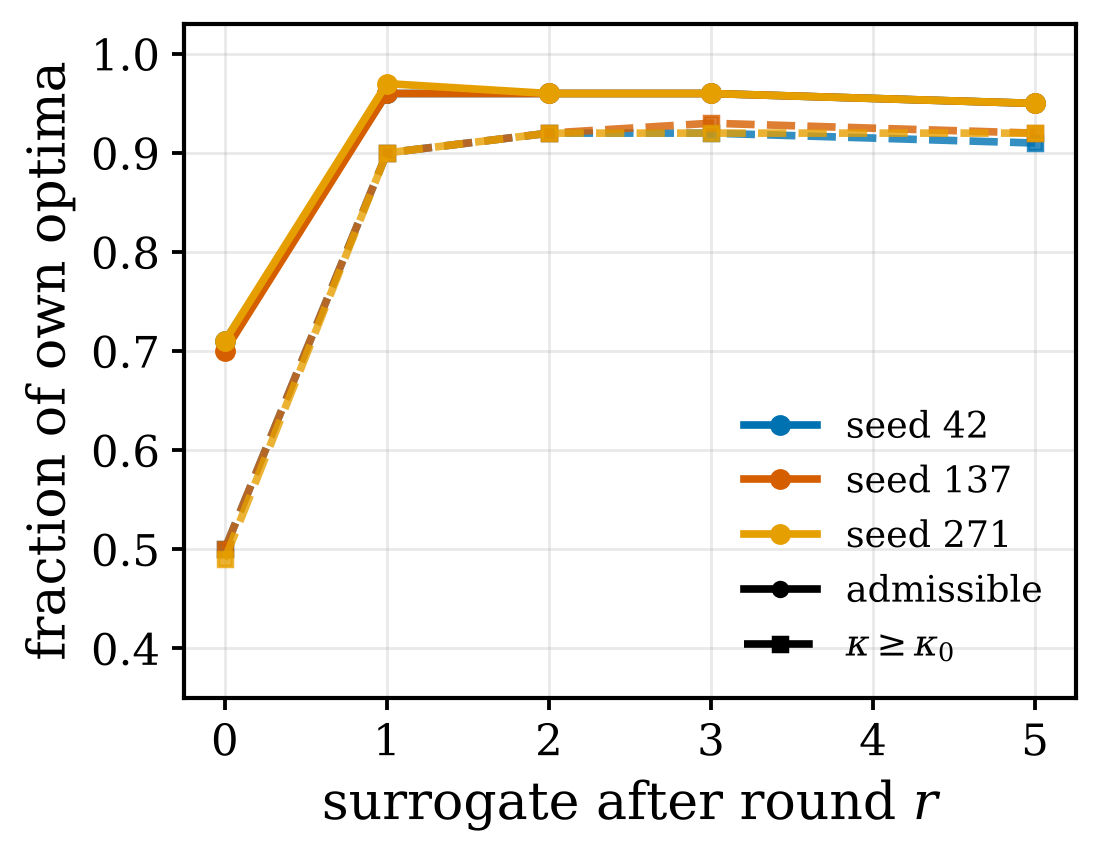}
        \caption{}
        \label{fig:training_c}
    \end{subfigure}

    \vspace{0.6em}

    \begin{subfigure}[b]{0.29\textwidth}
        \centering
        \includegraphics[width=\textwidth, height=0.8\textwidth]{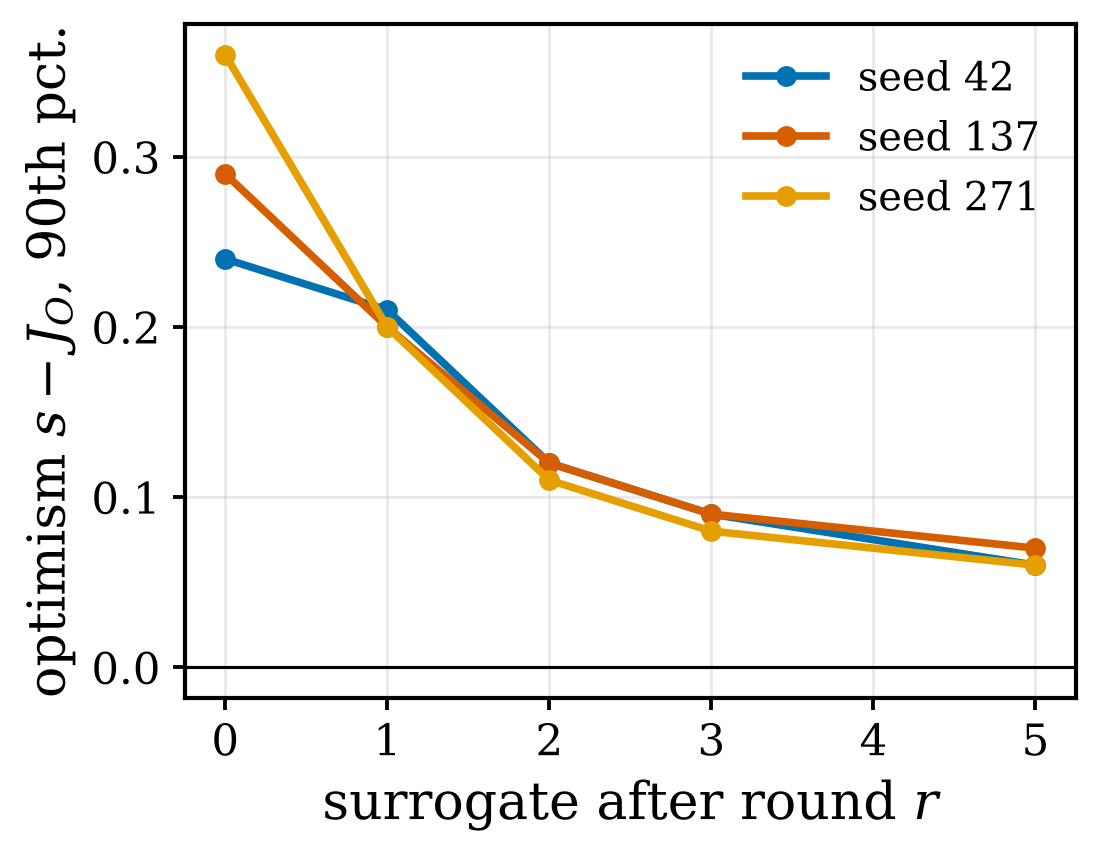}
        \caption{}
        \label{fig:training_d}
    \end{subfigure}
    \hfill
    \begin{subfigure}[b]{0.29\textwidth}
        \centering
        \includegraphics[width=\textwidth, height=0.8\textwidth]{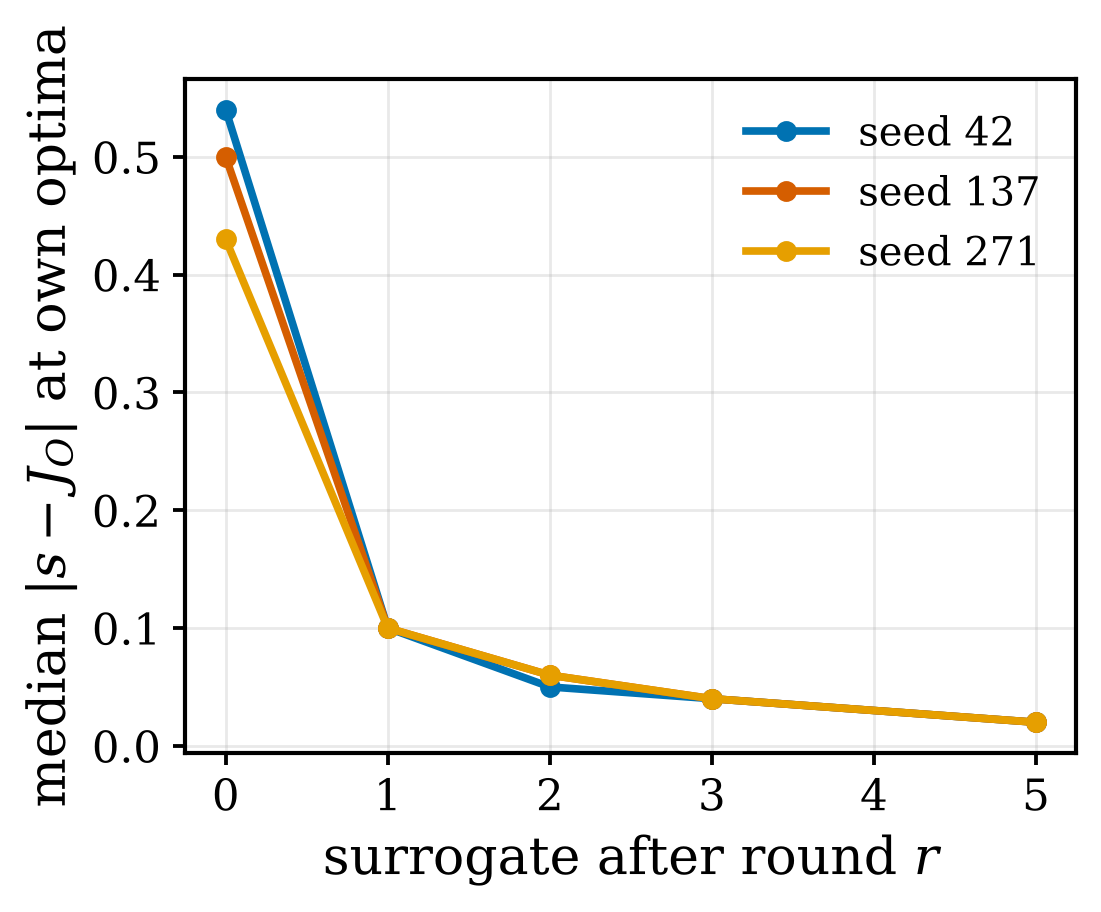}
        \caption{}
        \label{fig:training_e}
    \end{subfigure}
    \hfill
    \begin{subfigure}[b]{0.29\textwidth}
        \centering
        \includegraphics[width=\textwidth, height=0.8\textwidth]{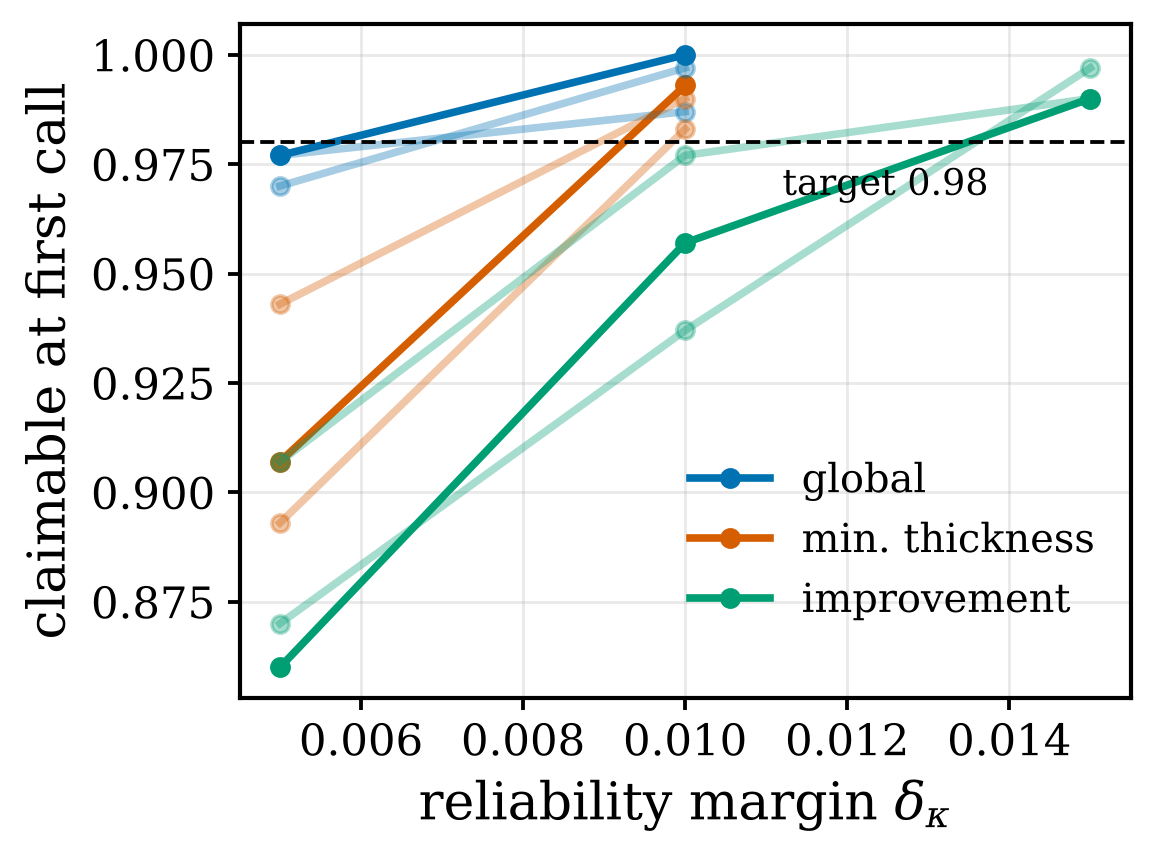}
        \caption{}
        \label{fig:training_f}
    \end{subfigure}

    \caption{Surrogate training across three seeds. (a)~Held-out error of $s$. (b)~Held-out error of $\chat$. (c)~Own optima admissible and confident. (d)~Optimism at own optima. (e)~Error at own optima. (f)~Reliability margin search.}
    \label{fig:training}
\end{figure*}

Figure~\ref{fig:training} shows that aggregation corrects the surrogate where the optimiser goes. At its own optima the round-0 surrogate is wrong in both directions. Besides the refused designs, it under-predicts the rest by a median of 0.34 to 0.47, while its upper decile over-predicts by 0.24 to 0.36. After one round \SI{96}{\percent} of the optima are admitted, and on fresh optima of the final surrogate the median error is 0.02. The held-out error falls at the same time, from 0.29 to 0.14--0.15, so local accuracy is not bought with global accuracy. The reliability margins come out as 0.01, 0.01 and 0.015 for global, thickness-constrained and improvement tasks, the same for all three seeds (panel~f).

\begin{figure*}[tb]
    \centering
    \begin{subfigure}[b]{0.46\textwidth}
        \centering
        \includegraphics[width=\textwidth, height=0.7\textwidth]{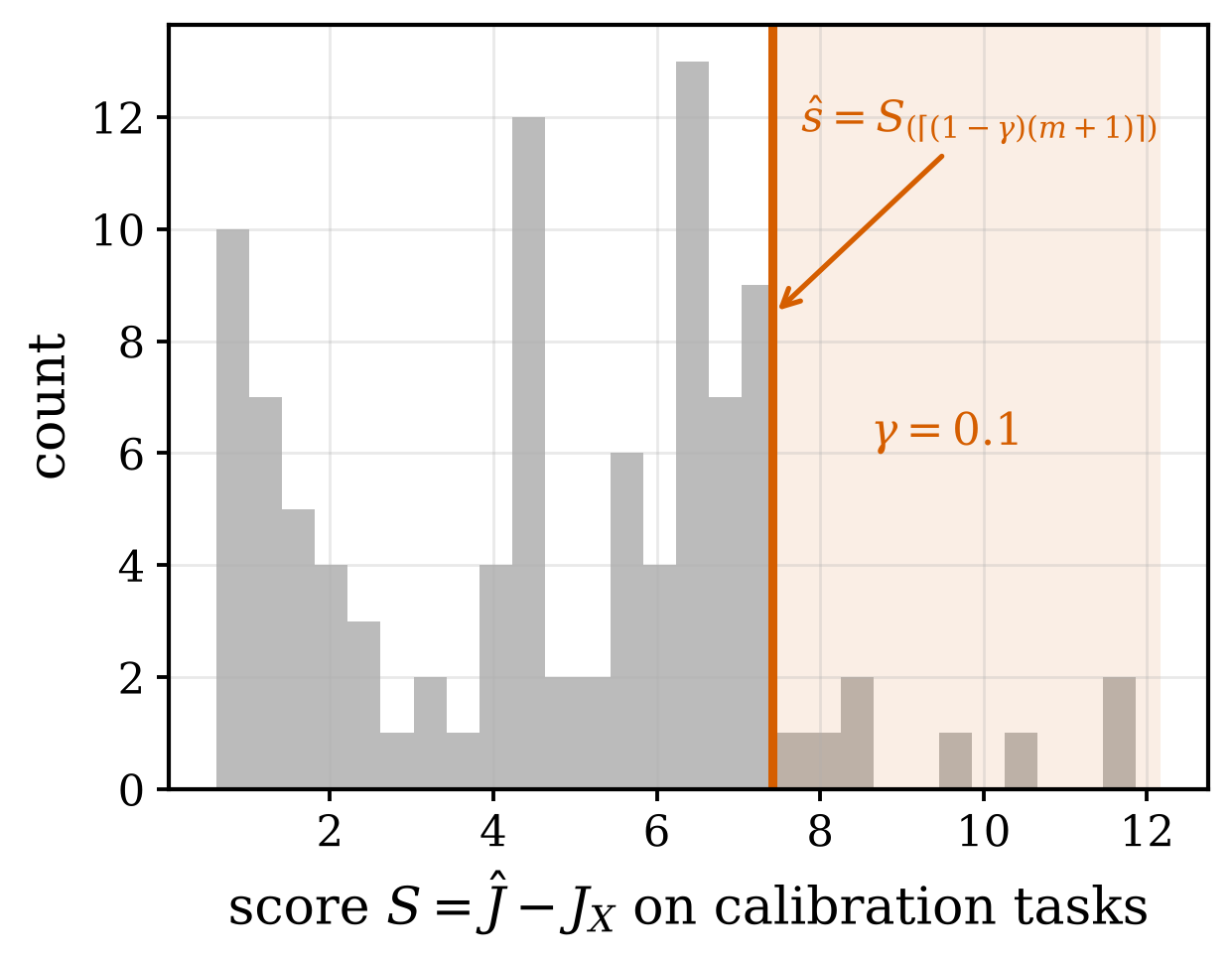}
        \caption{}
        \label{fig:certificate_a}
    \end{subfigure}
    \hfill
    \begin{subfigure}[b]{0.46\textwidth}
        \centering
        \includegraphics[width=\textwidth, height=0.7\textwidth]{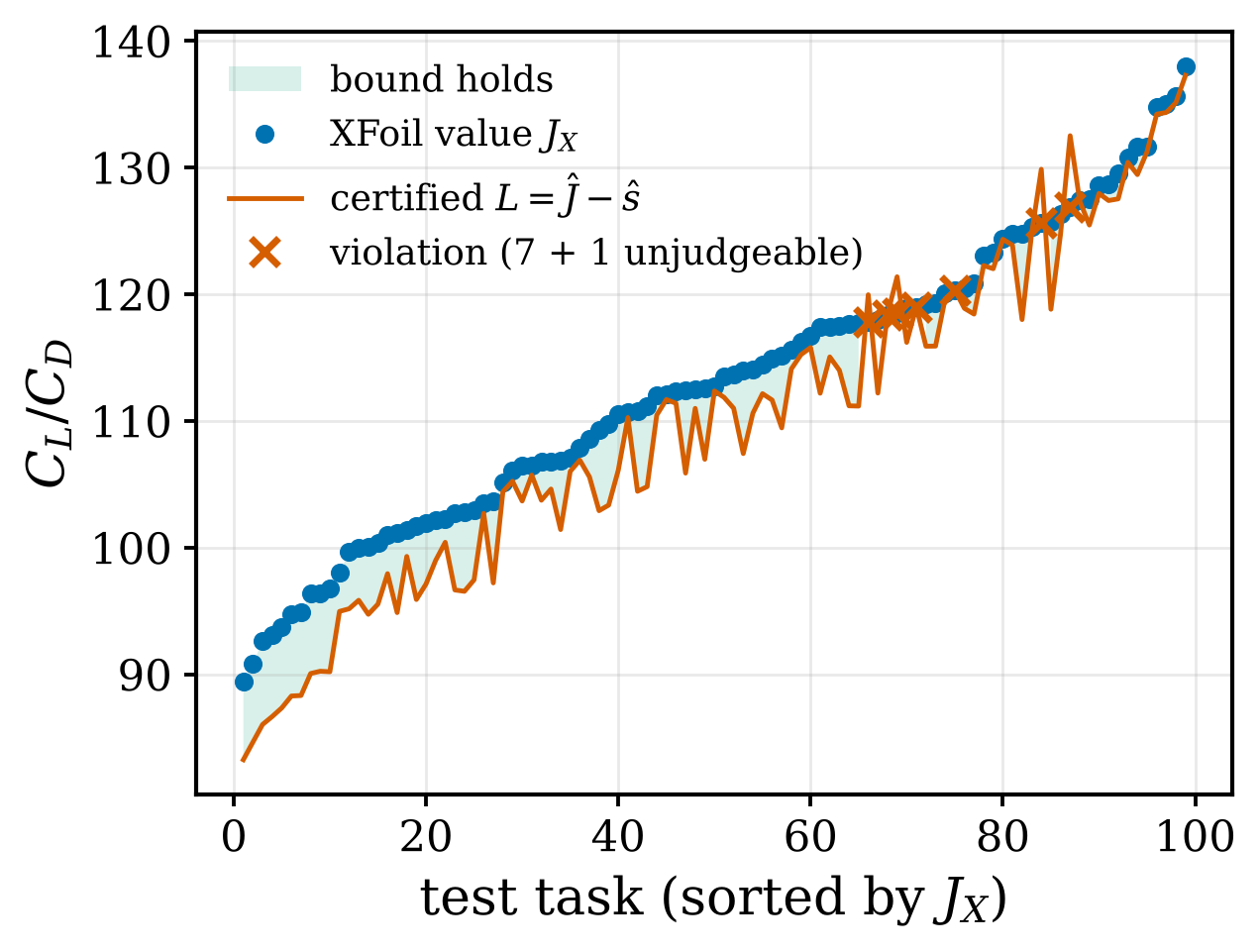}
        \caption{}
        \label{fig:certificate_b}
    \end{subfigure}
    \caption{Procedure-level certificate after one oracle call on the 200-condition benchmark. (a)~Calibration scores and the conformal margin. (b)~Certified bound against XFoil on the test conditions.}
    \label{fig:certificate}
\end{figure*}

Figure~\ref{fig:certificate} shows the certificate of the one-call procedure. Every calibration score is positive, mainly because tripped NeuralFoil rates sections higher than tripped XFoil; the surrogate itself differs from the oracle at the first design by a median of only 0.012, so \(\shat\) mainly corrects this offset at the selected designs. The bound holds on 92 of the 100 test conditions. Three of the eight misses fall within 0.06 of the bound, and one is a design that XFoil cannot score. The guarantee is marginal: by thirds of \(\alpha\) the coverage is 0.97, 0.88 and 0.91, and by thirds of \(Re\) 1.00, 0.88 and 0.88.

\subsubsection{Surrogate and aggregation} \label{sec:res-surrogate}

All three seed models pass G1, G2 and G3 (Table~\ref{tab:surrogate}, in \(C_L/C_D\) where applicable, with optimism \(s-\JO\)); the lower \SI{95}{\percent} bounds on first-design claimability are 0.969, 0.962 and 0.977. Each used \num{675600} oracle calls (\num{360000} in round~0, \num{288000} in rounds 1--4, \num{12000} in round~5 and \num{15600} for the gates) and took 1.1 to 1.5~h on one GPU node. The model trained without aggregation fails G2. It under-predicts at its own optima by a median of 0.58 and needs reliability margins two to five times larger. It is evaluated only as an ablation (Section~\ref{sec:res-abl}).

\begin{table}[tb]
\centering
\caption{Surrogate acceptance quantities.}
\label{tab:surrogate}
\small
\setlength{\tabcolsep}{2pt}
\begin{tabular}{@{}lcccc@{}}
\toprule
& Seed 42 & Seed 137 & Seed 271 & No agg. \\
\midrule
\multicolumn{5}{@{}l}{\emph{Held-out designs (G1)}} \\
MAE of $s$ $\downarrow$ & 0.151 & 0.139 & 0.140 & 0.297 \\
Spearman $\rho$ & 0.99993 & 0.99994 & 0.99994 & 0.99978 \\
MAE of $\chat$ $\downarrow$ & 0.0086 & 0.0080 & 0.0079 & 0.0186 \\
\midrule
\multicolumn{5}{@{}l}{\emph{Fresh optima passing the filter (G2)}} \\
Yield & 0.91 & 0.92 & 0.92 & 0.96 \\
Admissible & 1.00 & 1.00 & 1.00 & 1.00 \\
$\kappa\ge\kappa_0$ & 0.98 & 0.97 & 0.96 & 0.86 \\
Optimism, median & $-0.002$ & $-0.002$ & $-0.003$ & $-0.584$ \\
Optimism, p90 $\downarrow$ & $+0.04$ & $+0.04$ & $+0.04$ & $+0.12$ \\
Median $|s-\JO|$ $\downarrow$ & 0.016 & 0.017 & 0.016 & 0.608 \\
\midrule
\multicolumn{5}{@{}l}{\emph{Policy (G3)}} \\
First design claimable & 198/200 & 197/200 & 199/200 & -- \\
Ratio to multi-start & 1.000 & 1.000 & 1.000 & -- \\
\midrule
\multicolumn{5}{@{}l}{\emph{Calibrated before any benchmark task}} \\
$\eta$ & 0.0042 & 0.0034 & 0.0036 & 0.0080 \\
$\delta_\kappa$ (g./t./i.) & \multicolumn{3}{c}{0.01 / 0.01 / 0.015} & 0.05 / 0.05 / 0.03 \\
\bottomrule
\end{tabular}
\end{table}

\subsubsection{Calibration level} \label{sec:res-cal}

Coverage on the fixed test half, with its \SI{95}{\percent} interval, follows the nominal level across a twentyfold range of $\gamma$ (Table~\ref{tab:alpha}). Over 2000 random splits its mean is within 0.004 of $1-\gamma$, which exchangeability guarantees, so this checks the implementation rather than validity. A \SI{99}{\percent} guarantee lowers the median certified bound only from 110.8 to 106.3.

\begin{figure*}[tb]
    \centering
    \begin{subfigure}[b]{0.46\textwidth}
        \centering
        \includegraphics[width=\textwidth, height=0.7\textwidth]{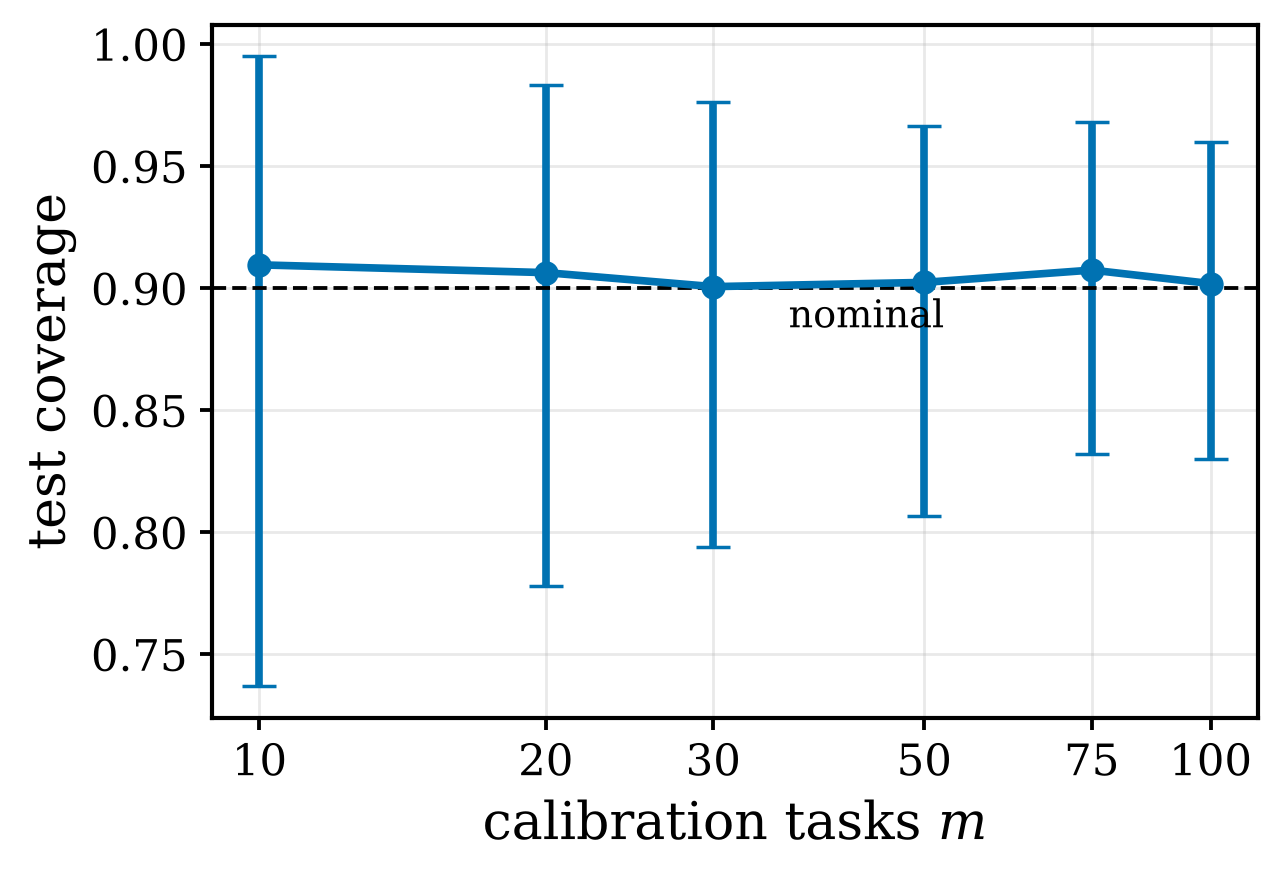}
        \caption{}
        \label{fig:calsize_a}
    \end{subfigure}
    \hfill
    \begin{subfigure}[b]{0.46\textwidth}
        \centering
        \includegraphics[width=\textwidth, height=0.7\textwidth]{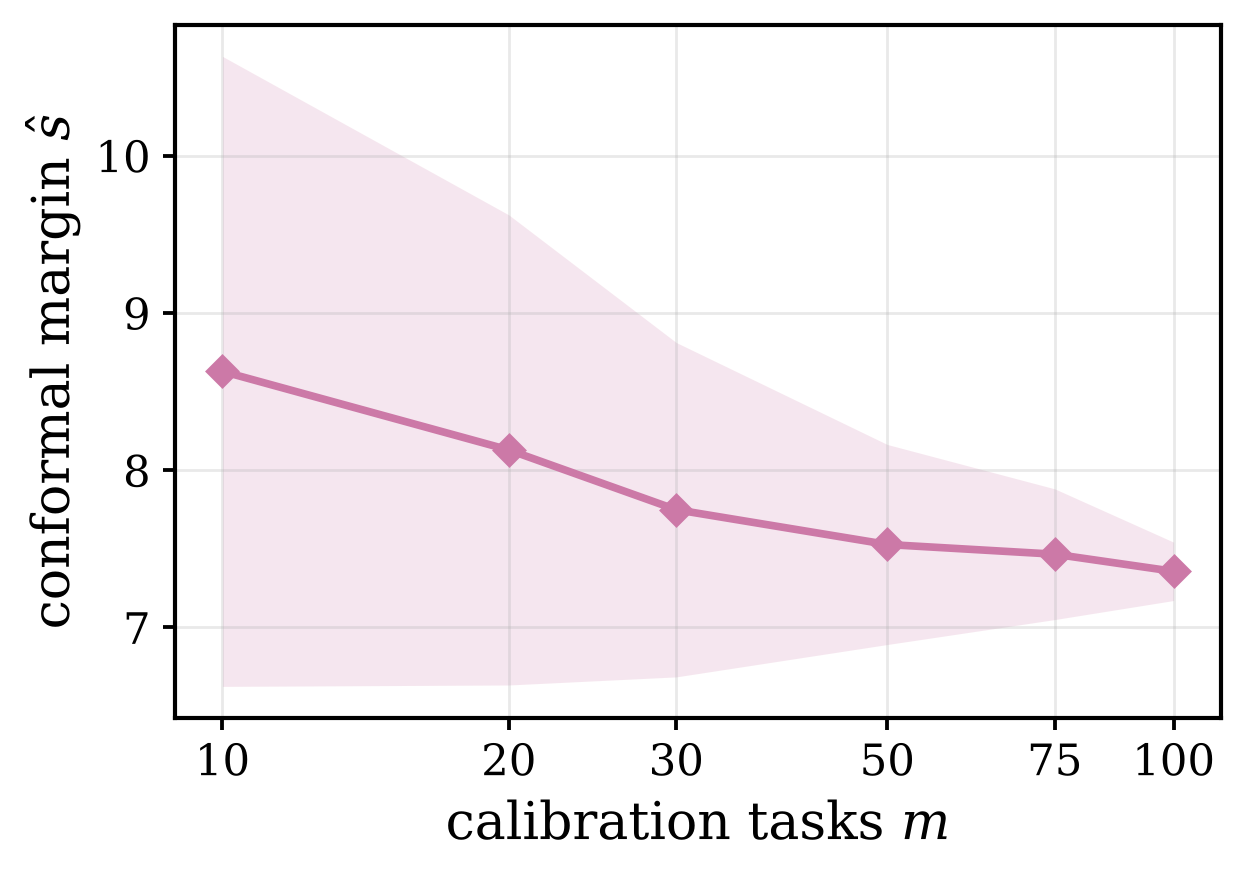}
        \caption{}
        \label{fig:calsize_b}
    \end{subfigure}
    \caption{Effect of the number of calibration tasks, 2000 random draws each. (a)~Test coverage. (b)~Conformal margin, excluding the draws (about \SI{5}{\percent} at $m=10$) in which it is infinite.}
    \label{fig:calsize}
\end{figure*}

Fewer calibration tasks widen the spread of the coverage but leave its mean at 0.90 to 0.91 (Figure~\ref{fig:calsize}). With 10 tasks the 5th percentile of the coverage is 0.74 and the margin $8.6\pm2.0$. With 100 tasks they are 0.83 and $7.36\pm0.19$. A small calibration set therefore costs tightness, not validity.

\begin{table}[tb]
\centering
\caption{Calibration sweep of the one-call procedure.}
\label{tab:alpha}
\small
\setlength{\tabcolsep}{3pt}
\begin{tabular}{@{}lcccc@{}}
\toprule
$\gamma$ & Coverage (test) & Random splits & $\shat$ & Med.\ $L$ \\
\midrule
0.01 & 0.98 {\footnotesize[0.93, 1.00]} & $0.990\pm0.014$ & 11.87 & 106.3 \\
0.05 & 0.95 {\footnotesize[0.89, 0.98]} & $0.951\pm0.030$ & 8.60 & 109.6 \\
0.10 & 0.92 {\footnotesize[0.85, 0.96]} & $0.901\pm0.042$ & 7.42 & 110.8 \\
0.20 & 0.84 {\footnotesize[0.75, 0.91]} & $0.803\pm0.054$ & 6.97 & 111.2 \\
\bottomrule
\end{tabular}
\end{table}

\subsubsection{Abstention and the certificate on selected designs} \label{sec:res-select}

The trust gate can also be judged as an abstention rule. A fresh set of \num{20000} designs was labelled by the oracle at random conditions in the training range, and \num{14020} of them were admissible. On these, the three ensemble signals more than halve the area under the risk--coverage curve (AURC) of random abstention, and the two signals of analysis reliability reduce it by about a third (Table~\ref{tab:abstention}). Risk is the MAE of $s$ on the designs still answered (0.139 at full coverage), $\Jlcb=\bar C_{L,\beta}/\bar C_{D,1-\beta}$ is a pessimistic objective formed from the member-averaged quantiles of Figure~\ref{fig:surrogate_arch} with $\beta=0.1$, the interval width is $\bar C_{L,1-\beta}/\bar C_{D,\beta}-\Jlcb$ and the gap is $s-\Jlcb$.

On all \num{20000} designs, the gate passes \SI{79}{\percent} of the admissible designs and none of the inadmissible ones. Of the designs it passes, \SI{94}{\percent} reach $\kappa\ge\kappa_0$, against \SI{3}{\percent} of those it rejects. The spread flags where the surrogate is uncertain and the reliability head flags where the analysis is uncertain, and Section~\ref{sec:res-abl} shows that the second is needed for a claimable first design.

\begin{table}[tb]
\centering
\caption{Abstention signals on \num{14020} admissible designs.}
\label{tab:abstention}
\small
\setlength{\tabcolsep}{4pt}
\begin{tabular}{@{}lccc@{}}
\toprule
Signal & AURC $\downarrow$ & Risk at 50\% & at 80\% \\
\midrule
Spread $\sigma$        & 0.066 & 0.060 & 0.084 \\
Interval width         & 0.064 & 0.057 & 0.083 \\
Gap to $\Jlcb$         & $\mathbf{0.063}$ & $\mathbf{0.056}$ & $\mathbf{0.083}$ \\
Reliability head $\chat$ & 0.091 & 0.081 & 0.104 \\
Oracle confidence $\kappa$ & 0.092 & 0.082 & 0.104 \\
Random                 & 0.142 & 0.144 & 0.141 \\
\bottomrule
\end{tabular}
\end{table}

Table~\ref{tab:procedure-cal} applies the same certificate, at $\gamma=0.1$, to the baselines. CRARL is covered at every budget without abstention, and the two other seed models give coverages of 0.93 to 0.98. Its median certified bound after one call, 110.8, is higher than that of every baseline after 64 calls and of SLSQP + conf.\ and TuRBO after 564 calls. CMA-ES after 564 calls has an infinite margin, because at least 10 of its 100 calibration outputs cannot be scored.

\begin{table}[tb]
\centering
\caption{Procedure-level certificate against XFoil at $\gamma=0.1$.}
\label{tab:procedure-cal}
\small
\setlength{\tabcolsep}{2.5pt}
\begin{tabular}{@{}llcccc@{}}
\toprule
Method & Calls & $\shat$ & Coverage & 95\% interval & Med.\ $L$ \\
\midrule
\textbf{CRARL} & 0   & 7.40 & 0.92 & $[0.85,0.96]$ & 110.8 \\
\textbf{CRARL} & 1   & 7.42 & 0.92 & $[0.85,0.96]$ & 110.8 \\
\textbf{CRARL} & 64  & 7.66 & 0.96 & $[0.90,0.99]$ & 110.6 \\
\textbf{CRARL} & 564 & 7.61 & 0.95 & $[0.89,0.98]$ & 110.6 \\
SLSQP + conf. & 64  & 9.78 & 0.95 & $[0.89,0.98]$ & 92.4 \\
SLSQP + conf. & 564 & 8.78 & 0.89 & $[0.81,0.94]$ & 109.1 \\
TuRBO & 64  & 11.50 & 0.94 & $[0.87,0.98]$ & 79.7 \\
TuRBO & 564 & 15.76 & 0.94 & $[0.87,0.98]$ & 100.4 \\
CMA-ES & 64  & 9.75 & 0.87 & $[0.79,0.93]$ & 67.7 \\
CMA-ES & 564 & $\infty$ & n/a & n/a & n/a \\
\bottomrule
\end{tabular}
\end{table}

\subsection{Comparative benchmarks} \label{sec:res-comparative}

\subsubsection{Pre-specified hypotheses} \label{sec:res-hyp}

All seven hypotheses fixed before the benchmark runs are met (Table~\ref{tab:hypotheses}, where oracle and XFoil indicate how designs are scored). H2 and the first part of H5 share the value 1.0001 because the refinement leaves the median ratio unchanged.

\begin{table*}[tb]
\centering
\caption{Pre-specified hypotheses, evaluated on test conditions only.}
\label{tab:hypotheses}
\small
\begin{tabular}{@{}cp{0.52\textwidth}p{0.33\textwidth}c@{}}
\toprule
& Statement & Result & Verdict \\
\midrule
1 & \emph{200 conditions, oracle.} The first design beats every baseline after 64 calls on at least \SI{90}{\percent} of conditions. & \SI{100}{\percent} against SLSQP + conf., TuRBO and CMA-ES. & Met \\
2 & \emph{200 conditions, oracle.} Median ratio of the first design to SLSQP + conf.\ after 564 calls is at least 0.99. & 1.0001. First design claimable on every condition. & Met \\
3 & \emph{200 conditions, XFoil.} CRARL after 64 calls beats every baseline after 164 calls on at least \SI{85}{\percent} of conditions, and its median difference to SLSQP + conf.\ after 564 calls is above $-1$. & \SI{98}{\percent}, \SI{97}{\percent} and \SI{100}{\percent}. Median difference $+0.01$. & Met \\
4 & \emph{200 conditions.} At 0, 1, 64 and 564 calls the 95\% interval of the coverage contains 0.90 or lies above it, with at most \SI{5}{\percent} abstention, and the median certified bound after one call exceeds that of every baseline after 64 calls. & Coverage 0.92, 0.92, 0.96 and 0.95, no abstention. 110.8 against at most 92.4. & Met \\
5 & \emph{200 conditions, oracle; 17 conditions, XFoil.} Median ratio to SLSQP + conf.\ of at least 0.998 after 564 and 5000 calls, respectively. & 1.0001 and 0.9997. & Met \\
6 & \emph{AirFRANS, XFoil.} After 64 calls the median gain is within 1 of the best baseline after 500 calls, at least \SI{95}{\percent} of outputs can be scored, and $\shat$ is finite. & 33.66 against 33.70. All outputs scored. $\shat=7.06$. & Met \\
7 & \emph{Thickness-constrained, oracle.} The first design beats SLSQP + conf.\ after 64 calls on at least \SI{90}{\percent} and after 164 calls on at least \SI{70}{\percent} of conditions, with a median ratio to its 564-call design of at least 0.99. & \SI{99}{\percent}, \SI{95}{\percent} and 0.9994. & Met \\
\bottomrule
\end{tabular}
\end{table*}

\subsubsection{Component ablation} \label{sec:res-abl}

Table~\ref{tab:ablation} removes one component at a time, against SLSQP + conf.\ after 564 calls. The policy and the multi-start search each reach the full first-design value on their own, so the policy has absorbed the per-task search; its gain is speed, 2.6~s per task against 17.5~s with the 64 starts. The exact inner solve makes every first design claimable instead of \SI{96}{\percent}. The trust-region back-end never improves on the first design, whereas the default back-end reaches 64 to 36 after 564 calls.

The reliability head and aggregation are needed for a claimable first design. Without the head, only \SI{24}{\percent} of first designs are claimable and the zero-call certificate covers 0.61. Without aggregation, the first design loses 20 to 80 under the oracle. That model looks better under XFoil because its larger margins place its designs at higher oracle confidence (median 0.929 against 0.922), where NeuralFoil and XFoil agree more closely, but it pays in oracle value and coverage.

\begin{table}[tb]
\centering
\caption{Component ablation, 200-condition benchmark.}
\label{tab:ablation}
\small
\setlength{\tabcolsep}{2.5pt}
\begin{tabular}{@{}lccccc@{}}
\toprule
& Claim. & \multicolumn{2}{c}{1 call} & 564 calls & Cov. \\
\cmidrule(lr){3-4}
Configuration & call 1 & Oracle & XFoil & XFoil & 0 calls \\
\midrule
\textbf{Full}        & 1.00 & \WL{71}{29} & \WL{53}{46} & \WL{64}{36} & 0.92 \\
Policy only          & 1.00 & \WL{71}{29} & \WL{53}{46} & \WL{65}{35} & 0.93 \\
Multi-start only     & 1.00 & \WL{71}{29} & \WL{53}{46} & \WL{64}{36} & 0.92 \\
No exact solve       & 0.96 & \WL{65}{35} & \WL{54}{45} & \WL{65}{35} & 0.94 \\
Trust-region back-end & 1.00 & \WL{71}{29} & \WL{53}{46} & \WL{53}{46} & 0.92 \\
No reliability head  & 0.24 & \WL{24}{76} & \WL{18}{81} & \WL{59}{40} & 0.61 \\
No aggregation       & 1.00 & \WL{20}{80} & \WL{60}{40} & \WL{78}{22} & 0.86 \\
\bottomrule
\end{tabular}
\end{table}

\subsubsection{Improved designs} \label{sec:res-improve}

\begin{figure*}[tb]
    \centering
    \begin{subfigure}[b]{0.58\textwidth}
        \centering
        \includegraphics[width=\textwidth]{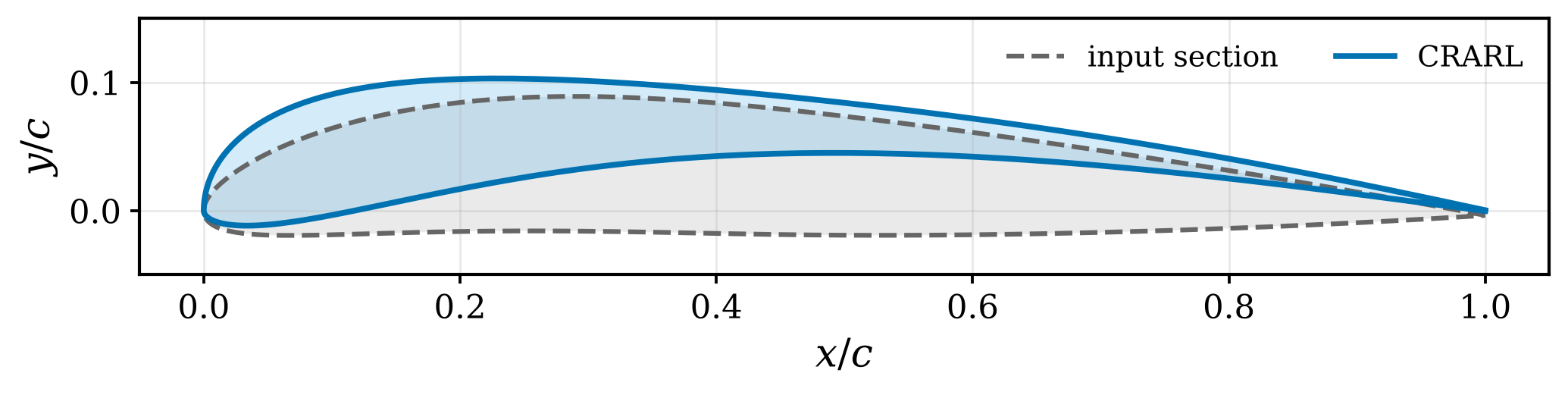}
        \caption{}
        \label{fig:improver_geom_a}
    \end{subfigure}
    \hfill
    \begin{subfigure}[b]{0.29\textwidth}
        \centering
        \includegraphics[width=\textwidth]{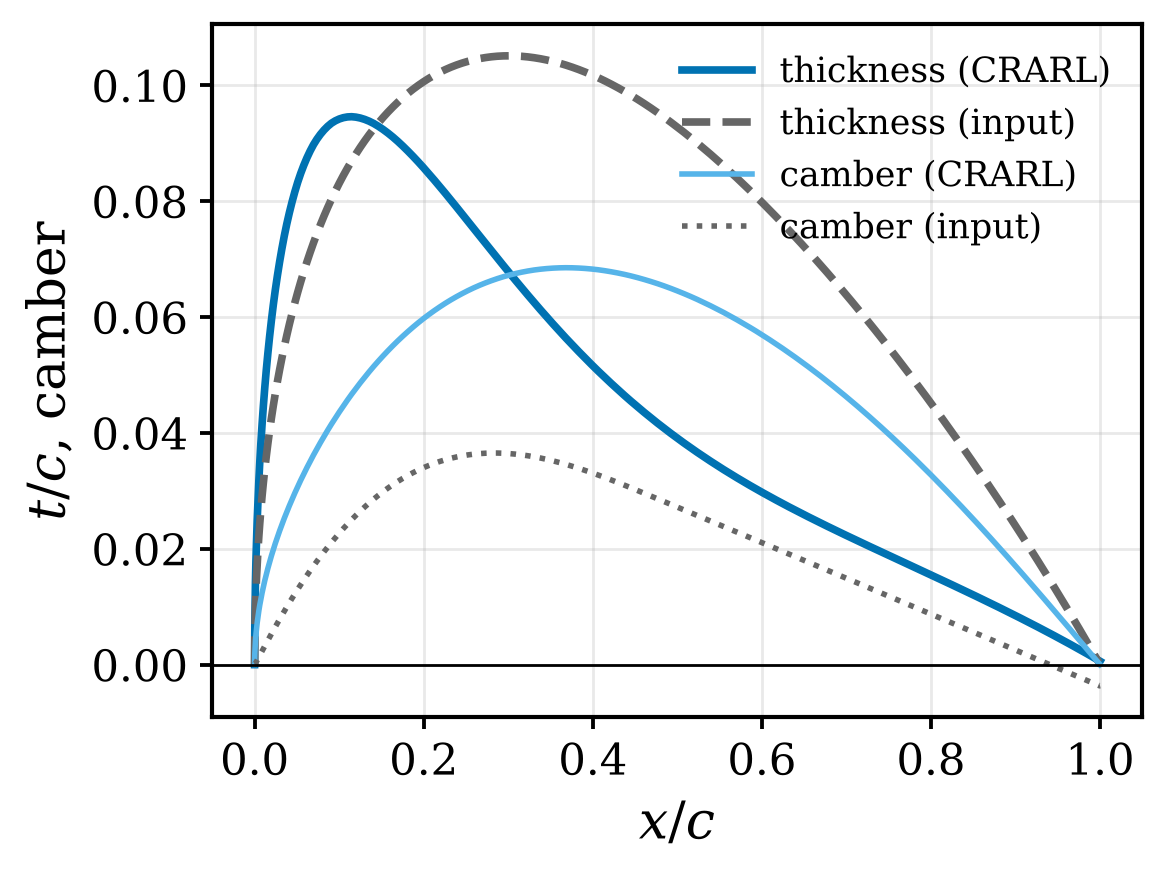}
        \caption{}
        \label{fig:improver_geom_b}
    \end{subfigure}

    \vspace{0.8em}

    \begin{subfigure}[b]{0.29\textwidth}
        \centering
        \includegraphics[width=\textwidth]{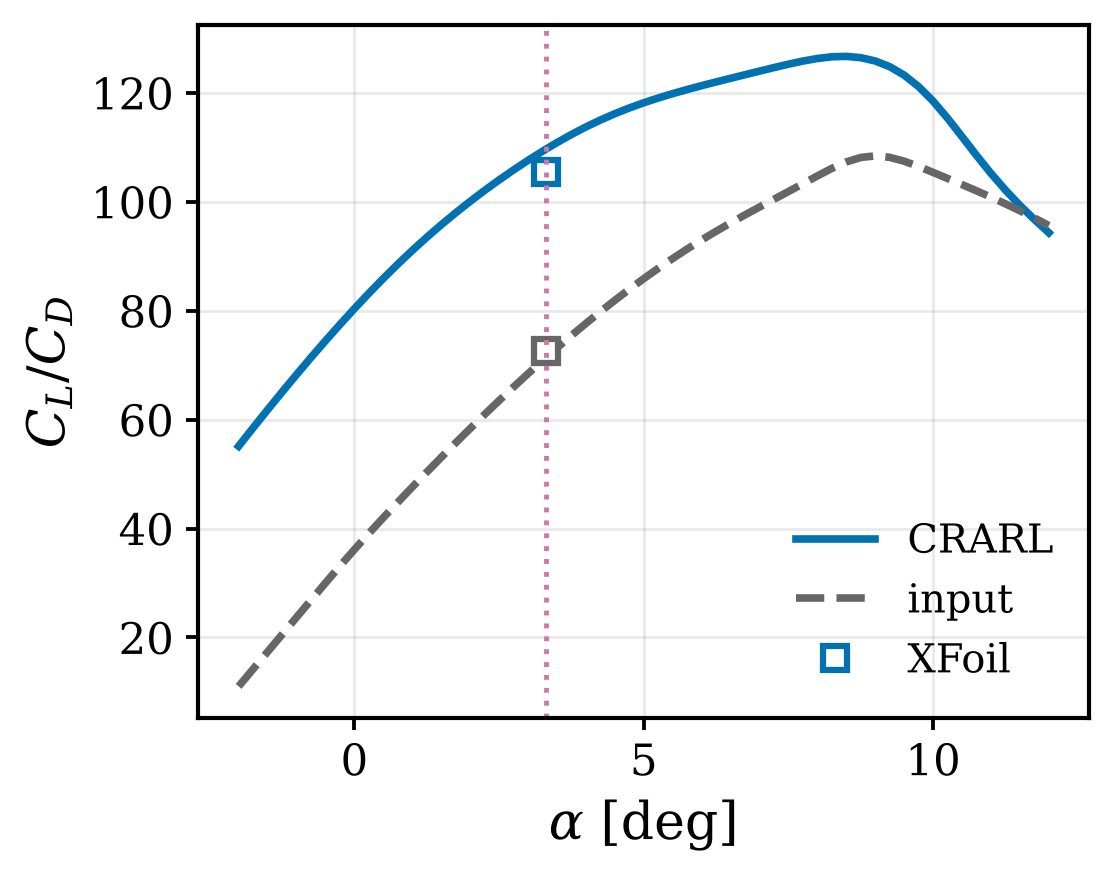}
        \caption{}
        \label{fig:improver_aero_a}
    \end{subfigure}
    \hfill
    \begin{subfigure}[b]{0.29\textwidth}
        \centering
        \includegraphics[width=\textwidth]{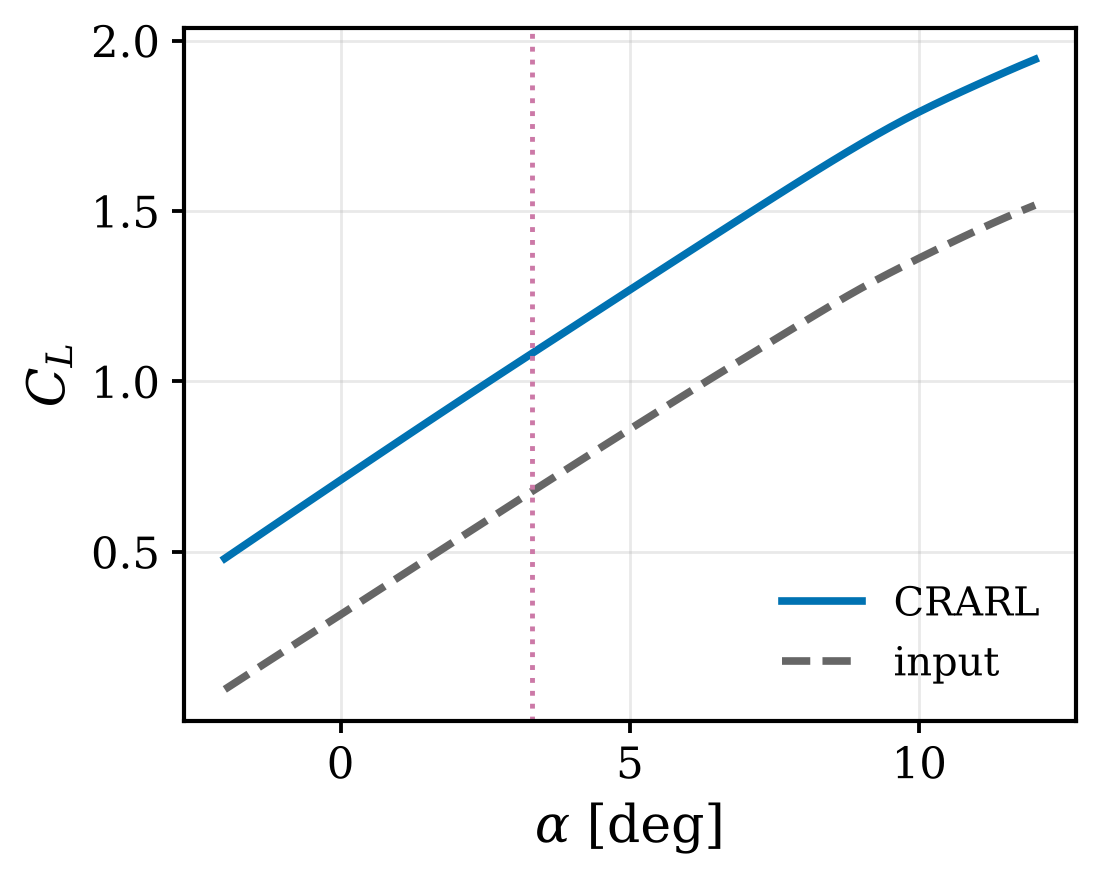}
        \caption{}
        \label{fig:improver_aero_b}
    \end{subfigure}
    \hfill
    \begin{subfigure}[b]{0.29\textwidth}
        \centering
        \includegraphics[width=\textwidth]{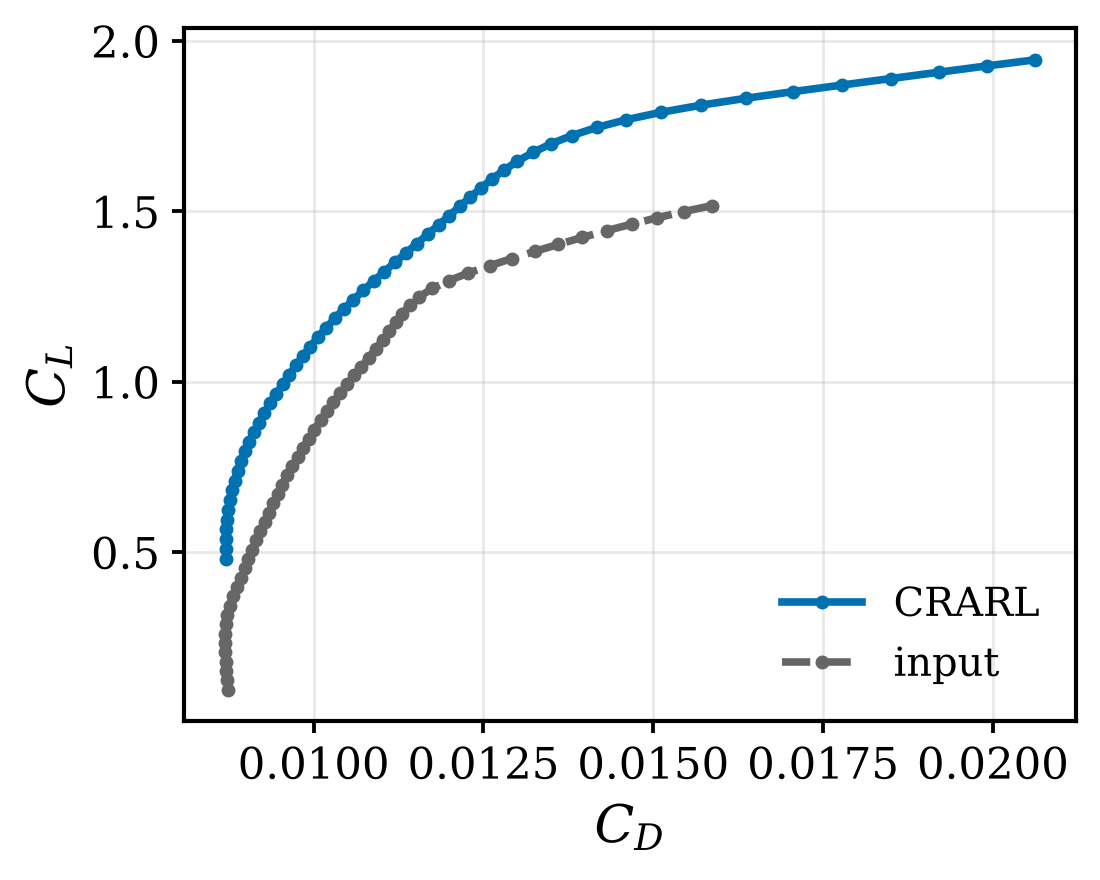}
        \caption{}
        \label{fig:improver_aero_c}
    \end{subfigure}

    \caption{Improved AirFRANS test section~34 at $\alpha=3.31^{\circ}$, $Re=3.38\times10^{6}$. (a)~Geometry. (b)~Thickness and camber. (c)~Lift-to-drag ratio. (d)~Lift curve. (e)~Drag polar.}
    \label{fig:improver}
\end{figure*}

Figure~\ref{fig:improver} shows AirFRANS test section~34 improved at its own condition with 500 calls. XFoil rates the input at 72.6 and the output at 105.5, a gain close to the median of the test sections. The output uses almost the whole permitted change, with an RMS ordinate change of 0.028 chord and a maximum thickness at the \SI{90}{\percent} limit of the shape rule. Camber rises from 0.037 to 0.068 and the thickest point moves forward. The improved section has the higher lift-to-drag ratio at \SI{96}{\percent} of the incidences between $-2^{\circ}$ and $12^{\circ}$, so the gain at the design point does not narrow the operating range.

Table~\ref{tab:airfrans} covers all 105 AirFRANS test sections; gain is the median XFoil gain over the input, scored is the fraction of returned designs XFoil can score, and the certificate is calibrated on 54 sections and tested on the other 51. After 64 calls CRARL matches the best baseline after 500 calls. Section by section it is level with SLSQP + conf.\ (56 to 49, $p=0.56$, median paired difference 0.00) and ahead of CMA-ES and TuRBO on 93 and 94 sections. After one call it is behind SLSQP + conf.\ on 82 sections ($p\approx3\times10^{-9}$), by a median paired difference of 0.17, and it finds no claimable design for 2 sections. From 64 calls on, every output on all 530 eligible AirFRANS sections, including 425 from the AirFRANS training split, is claimable and inside the shape rule. One test section shows the limit of improving under the oracle, since its claimed gain becomes a loss of 15.0 under XFoil.

\begin{table}[tb]
\centering
\caption{Improvement of the 105 AirFRANS test sections.}
\label{tab:airfrans}
\small
\setlength{\tabcolsep}{3pt}
\begin{tabular}{@{}lccccc@{}}
\toprule
Method & Calls & Gain & Scored & $\shat$ & Cov. \\
\midrule
\textbf{CRARL} & 1   & 32.8 & 1.00 & 7.05 & 0.92 \\
\textbf{CRARL} & 64  & 33.7 & 1.00 & 7.06 & 0.92 \\
\textbf{CRARL} & 500 & $\mathbf{33.9}$ & 1.00 & 7.34 & 0.94 \\
SLSQP + conf.  & 500 & 33.7 & 0.99 & 7.46 & 0.94 \\
SLSQP (local)  & 500 & 33.7 & 0.99 & 7.39 & 0.88 \\
CMA-ES (local) & 500 & 31.9 & 0.97 & 10.83 & 0.94 \\
TuRBO (local)  & 500 & 31.5 & 0.97 & 9.37 & 0.96 \\
SLSQP (robust) & 500 & 30.9 & 1.00 & 5.76 & 0.92 \\
IPOPT + conf.  & 500 & 21.1 & 1.00 & 9.05 & 0.90 \\
Random (local) & 500 & 11.8 & 0.99 & 2.38 & 0.88 \\
\bottomrule
\end{tabular}
\end{table}

\subsubsection{Stress tests} \label{sec:res-stress}

\begin{figure*}[tb]
    \centering
    \begin{subfigure}[b]{0.48\textwidth}
        \centering
        \includegraphics[width=\textwidth]{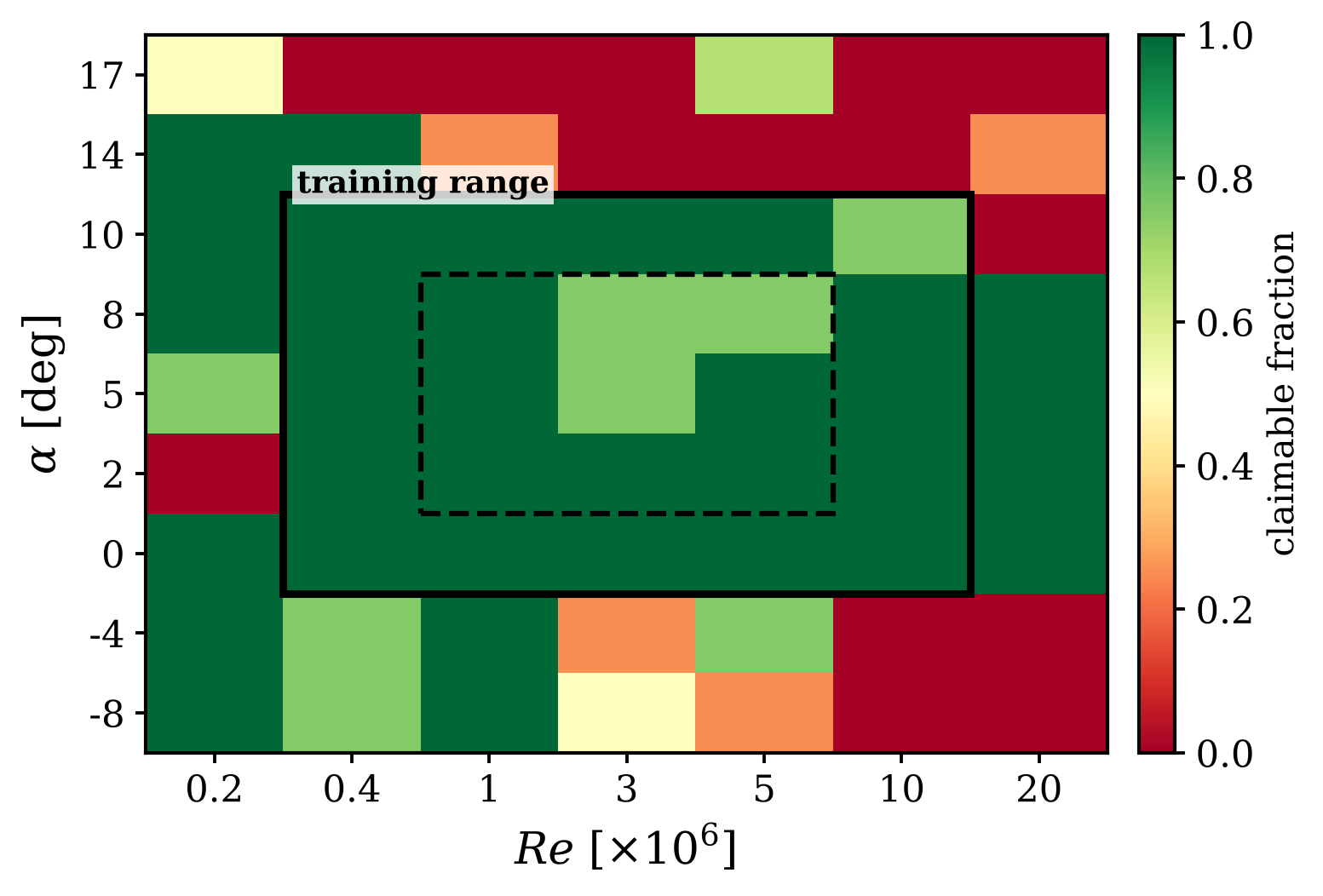}
        \caption{}
        \label{fig:offdesign_a}
    \end{subfigure}
    \hfill
    \begin{subfigure}[b]{0.48\textwidth}
        \centering
        \includegraphics[width=\textwidth]{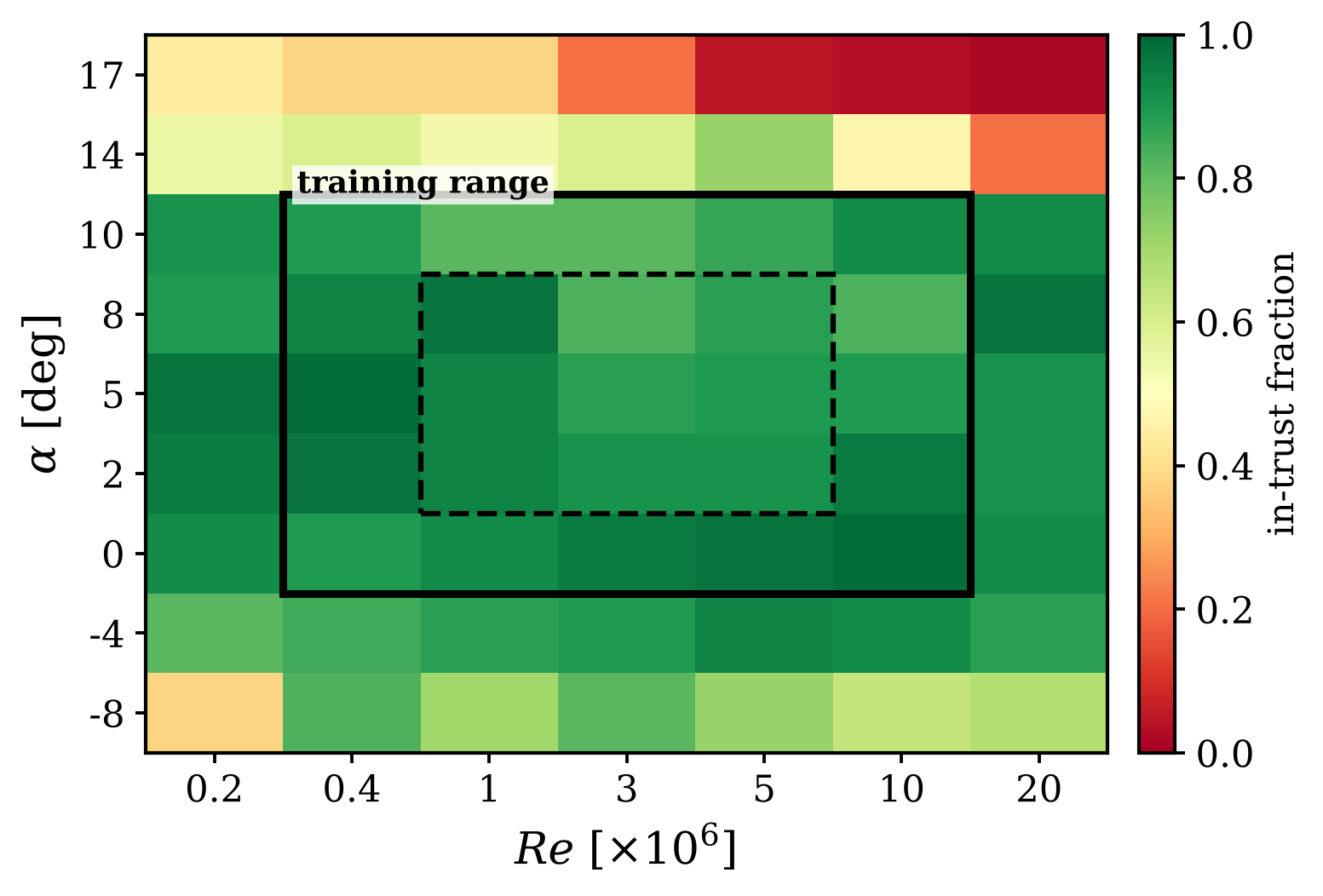}
        \caption{}
        \label{fig:offdesign_b}
    \end{subfigure}
    \caption{Behaviour outside the training range. (a)~Claimable candidates. (b)~Designs inside the gate.}
    \label{fig:offdesign}
\end{figure*}

Figure~\ref{fig:offdesign} sweeps the operating condition beyond the training range; its solid box marks the training range and its dashed box the range of the 200-condition benchmark. Inside the range the gate passes \SI{91}{\percent} of ascended designs and the surrogate matches the oracle to a median relative difference of \num{2e-4}. At $\alpha=14^{\circ}$ and $17^{\circ}$ the gate passes only \SI{37}{\percent} on average, and fewer than half of the retained candidates are claimable.

Reynolds number matters much less than incidence. Outside the Reynolds range the gate still passes \SI{93}{\percent} of designs and the surrogate stays accurate. At $\alpha=-8^{\circ}$, however, the gate passes \SI{68}{\percent} of designs although the median relative difference reaches \SI{30}{\percent}, because the ensemble members agree on the same wrong extrapolation. A deployed model should therefore decline tasks outside its training range by a direct range check, and the certificate does not extend to such tasks.

\subsubsection{Baseline comparison under a metered oracle} \label{sec:res-bench}

Under XFoil, the first design of CRARL is ahead of every baseline after 64 calls on 99 conditions and level with SLSQP + conf.\ after 564 calls (Table~\ref{tab:bench-main}; $p=0.55$, and 25 wins, 65 ties and 9 losses within \SI{0.5}{\percent}). TuRBO and CMA-ES remain behind it even after 564 calls. The two other seed models give the same picture.

\begin{table*}[tb]
\centering
\caption{200-condition benchmark, 100 test conditions: wins\,/\,losses of CRARL (median ratio).}
\label{tab:bench-main}
\small
\begin{tabular}{@{}llcccc@{}}
\toprule
& & \multicolumn{3}{c}{CRARL after 1 call vs.\ baseline after} & 564 vs.\ 564 \\
\cmidrule(lr){3-5}\cmidrule(lr){6-6}
Baseline & Judge & 64 calls & 164 calls & 564 calls & calls \\
\midrule
SLSQP + conf. & XFoil  & \WL{99}{1} (1.139) & \WL{97}{3} (1.034) & \WL{53}{46} (1.000) & \WL{64}{36} (1.000) \\
TuRBO         & XFoil  & \WL{99}{1} (1.289) & \WL{96}{4} (1.079) & \WL{94}{6} (1.041) & \WL{94}{6} (1.041) \\
CMA-ES        & XFoil  & \WL{99}{1} (1.565) & \WL{99}{1} (1.118) & \WL{96}{4} (1.020) & \WL{96}{4} (1.020) \\
\midrule
SLSQP + conf. & Oracle & \WL{100}{0} (1.154) & \WL{100}{0} (1.027) & \WL{71}{29} (1.000) & \WL{78}{22} (1.000) \\
TuRBO         & Oracle & \WL{100}{0} (1.286) & \WL{86}{14} (1.046) & \WL{71}{29} (1.011) & \WL{73}{27} (1.011) \\
CMA-ES        & Oracle & \WL{100}{0} (1.524) & \WL{100}{0} (1.099) & \WL{54}{46} (1.004) & \WL{54}{46} (1.004) \\
\bottomrule
\end{tabular}
\end{table*}

\begin{figure*}[tb]
    \centering
    \begin{subfigure}[b]{0.48\textwidth}
        \centering
        \includegraphics[width=\textwidth]{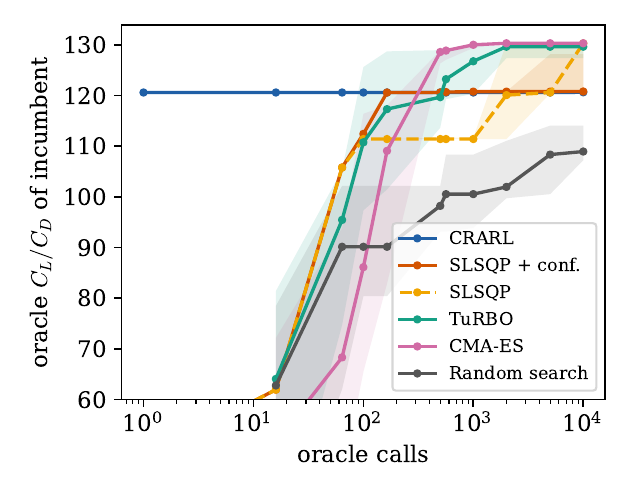}
        \caption{}
        \label{fig:bench-convergence_a}
    \end{subfigure}
    \hfill
    \begin{subfigure}[b]{0.48\textwidth}
        \centering
        \includegraphics[width=\textwidth]{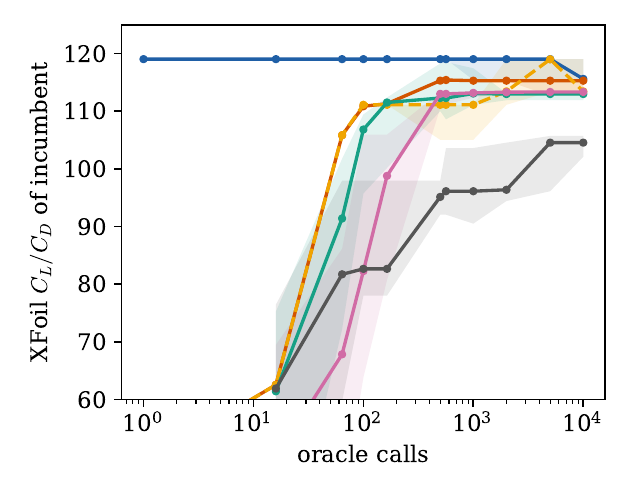}
        \caption{}
        \label{fig:bench-convergence_b}
    \end{subfigure}
    \caption{Incumbent against oracle calls at $\alpha=4^{\circ}$, $Re=3\times10^{6}$, median and range of five run seeds. (a)~Oracle value. (b)~XFoil value.}
    \label{fig:bench-convergence}
\end{figure*}

At a single condition (Figure~\ref{fig:bench-convergence}, Table~\ref{tab:single}) the first design of CRARL, identical in every seed because the proposal is deterministic, scores 119.0 under XFoil, the best value of any method at any budget. CMA-ES, TuRBO and SLSQP without the confidence constraint reach oracle values near 130 that XFoil rates at about 113, because they are credited with designs of low oracle confidence. With a long budget, CRARL itself drifts in three of five seeds to a design that the oracle prefers by about 0.05 and XFoil rates at 115.4 to 115.6, in the basin where SLSQP + conf.\ converges.

\begin{table}[tb]
\centering
\caption{Single condition: median XFoil (oracle) value, five seeds.}
\label{tab:single}
\small
\setlength{\tabcolsep}{3pt}
\begin{tabular}{@{}lccc@{}}
\toprule
Method & 100 calls & 1000 calls & \num{10000} calls \\
\midrule
\textbf{CRARL} & $\mathbf{119.0}$ (120.6) & $\mathbf{119.0}$ (120.6) & $\mathbf{115.6}$ (120.7) \\
SLSQP + conf.  & 110.9 (112.5) & 115.3 (120.8) & 115.3 (120.8) \\
SLSQP          & 111.1 (111.4) & 111.1 (111.4) & 113.4 (130.3) \\
TuRBO$^{\dagger}$ & 106.8 (110.8) & 113.1 (126.8) & 113.0 (129.7) \\
CMA-ES         & 82.3 (86.1)   & 113.2 (130.0) & 113.3 (130.3) \\
Random search  & 82.7 (90.2)   & 96.1 (100.6)  & 104.5 (109.0) \\
\bottomrule
\multicolumn{4}{@{}l}{\footnotesize $^{\dagger}$Limited to \num{2000} calls.}
\end{tabular}
\end{table}

Across 17 conditions and three run seeds (Table~\ref{tab:anytime}), one call of CRARL reaches 0.998 of the best baseline value after \num{5000} calls, a level SLSQP + conf.\ needs 564 calls to match.

\begin{table*}[tb]
\centering
\caption{17-condition benchmark: median XFoil value relative to the best baseline after \num{5000} calls.}
\label{tab:anytime}
\small
\begin{tabular}{@{}lcccccc@{}}
\toprule
Method & 1 call & 64 & 164 & 564 & 1000 & 5000 \\
\midrule
\textbf{CRARL}      & $\mathbf{0.998}$ & $\mathbf{0.999}$ & $\mathbf{0.999}$ & $\mathbf{0.999}$ & $\mathbf{0.999}$ & 0.999 \\
SLSQP + conf.       & 0.490 & 0.886 & 0.961 & $\mathbf{0.999}$ & $\mathbf{0.999}$ & $\mathbf{1.000}$ \\
TuRBO$^{\dagger}$   & n/a   & 0.809 & 0.948 & 0.990 & 0.991 & 0.992 \\
CMA-ES              & n/a   & 0.664 & 0.861 & 0.979 & 0.989 & 0.996 \\
Random search       & 0.234 & 0.676 & 0.729 & 0.792 & 0.809 & 0.886 \\
\bottomrule
\multicolumn{7}{@{}l}{\footnotesize $^{\dagger}$Limited to \num{2000} calls. n/a: no incumbent after one call.}
\end{tabular}
\end{table*}

After 564 calls the claim exceeds the XFoil value by a median of \SI{4.3}{\percent} for CRARL and 4.9 to \SI{6.1}{\percent} for the baselines. Because the reliability constraint keeps its designs at oracle confidence of at least 0.90, where the oracle and the judge agree more closely, its lead over TuRBO and CMA-ES is larger under XFoil than under the oracle. Conservative objectives in offline model-based optimisation rest on the same effect~\cite{trabucco2021}.

\subsubsection{Thickness-constrained design} \label{sec:res-tc}

Adding a minimum thickness drawn from $[0.08,0.14]$ to each condition narrows the margins (Table~\ref{tab:thick}). Under the oracle the first design is still ahead of SLSQP + conf.\ after 64 and 164 calls on 99 and 95 conditions, and reaches 0.9994 of its 564-call value. Under XFoil it loses to SLSQP + conf.\ after 564 calls on 66 conditions, with a median ratio of 0.999. Two effects explain this. The gradient baseline converges faster when the constraint is active, and NeuralFoil and XFoil differ more for thick sections (about \SI{6}{\percent}), so small oracle differences say less about the XFoil ranking. The loss is significant ($p=0.002$) but small, with 65 of the 100 conditions within \SI{0.5}{\percent}. The first design is claimable on 99 of the 100 test conditions.

On the fixed split the certificate covers 0.81 to 0.83, below the nominal level. Over 2000 random splits the mean coverage is 0.900 (5th to 95th percentile 0.83 to 0.96), as exchangeability guarantees, and the fixed split lies near the 5th percentile because its test half has a heavier upper tail of scores. The margin, 10.4 to 11.1, is larger than without the constraint, for the reason given above.

\begin{table*}[tb]
\centering
\caption{Thickness-constrained benchmark: wins\,/\,losses of CRARL (median ratio).}
\label{tab:thick}
\small
\begin{tabular}{@{}llcccc@{}}
\toprule
& & \multicolumn{3}{c}{CRARL after 1 call vs.\ baseline after} & 564 vs.\ 564 \\
\cmidrule(lr){3-5}\cmidrule(lr){6-6}
Baseline & Judge & 64 calls & 164 calls & 564 calls & calls \\
\midrule
SLSQP + conf. & XFoil  & \WL{91}{9} (1.065) & \WL{82}{18} (1.007) & \WL{34}{66} (0.999) & \WL{55}{45} (1.000) \\
TuRBO         & XFoil  & \WL{98}{2} (1.282) & \WL{91}{9} (1.046) & \WL{78}{22} (1.010) & \WL{81}{19} (1.011) \\
CMA-ES        & XFoil  & \WL{98}{1} (1.462) & \WL{95}{5} (1.083) & \WL{72}{28} (1.006) & \WL{77}{23} (1.007) \\
\midrule
SLSQP + conf. & Oracle & \WL{99}{1} (1.126) & \WL{95}{5} (1.017) & \WL{38}{62} (0.999) & \WL{90}{10} (1.001) \\
TuRBO         & Oracle & \WL{99}{1} (1.303) & \WL{94}{6} (1.049) & \WL{69}{31} (1.009) & \WL{76}{24} (1.012) \\
CMA-ES        & Oracle & \WL{99}{1} (1.474) & \WL{98}{2} (1.090) & \WL{49}{51} (1.000) & \WL{62}{38} (1.003) \\
\bottomrule
\end{tabular}
\end{table*}

\subsubsection{Cost of a design at a new condition} \label{sec:res-amortised}

A search method must be re-run for every new condition, whereas CRARL returns a claimable design with one call. Within 164 calls, at most 5 of the 51 runs of any baseline reach the oracle value of that design, and random search never does (Table~\ref{tab:amortised}, which also gives the XFoil ratio to each baseline after \num{5000} calls).

Training costs \num{675600} oracle calls once. Since one call replaces the 564 calls that SLSQP + conf.\ needs for the same median XFoil value, the total breaks even after about \num{1200} tasks. The proposal takes a median of 19~s on two processor cores, whereas 564 SLSQP calls on NeuralFoil take about a second, so the call count favours CRARL only when an analysis costs more than about 0.03~s. The framework is therefore most useful when designs are needed at many conditions, such as polars, multi-point studies or families of sections, and a direct optimiser remains the economical choice for a single condition.

\begin{table}[tb]
\centering
\caption{Runs (of 51) reaching CRARL's first-design value.}
\label{tab:amortised}
\small
\setlength{\tabcolsep}{3pt}
\begin{tabular}{@{}lcccc@{}}
\toprule
& \multicolumn{3}{c}{Reached within} & \\
\cmidrule(lr){2-4}
Method & 164 & 564 & \num{5000} & XFoil ratio \\
\midrule
SLSQP + conf.      & 3 & 27 & 31 & 0.999 \\
TuRBO$^{\dagger}$  & 5 & 14 & 26 & 1.005 \\
CMA-ES             & 1 & 20 & 45 & 1.005 \\
Random search      & 0 & 0 & 0 & 1.123 \\
\bottomrule
\multicolumn{5}{@{}l}{\footnotesize $^{\dagger}$Limited to \num{2000} calls.}
\end{tabular}
\end{table}

\subsection{Limitations} \label{sec:limitations}

All claims in this study are verified against XFoil under the same trip condition as the oracle. XFoil shares no learned component with the pipeline, so this check is independent of both the policy and the surrogate. Agreement between NeuralFoil and XFoil confirms that the optimizer has not exploited oracle-specific artefacts. NeuralFoil was trained to reproduce XFoil, so this agreement shows fidelity to the panel-method model, not physical validation. The certificate is therefore an exact statement about XFoil, and the obvious next step is to evaluate the returned designs with RANS or higher-fidelity simulation. The study targets a well-defined, reproducible setting: two-dimensional incompressible flow with transition tripped at \SI{5}{\percent} chord, the lift-to-drag ratio at a single incidence as the objective, and no incidence uncertainty. The framework is not tied to this setting. It already accepts additional constraints and a Mach number input, so it can be extended directly to transonic conditions, multi-point and multi-objective formulations, and robust design over incidence.

At large budgets the framework is level with, not ahead of, sequential quadratic programming with the confidence constraint. After one call it wins 53 to 46 under XFoil against that baseline after 564 calls, and under the minimum-thickness constraint it loses 34 to 66, with median ratios of 1.000 and 0.999. That baseline uses finite differences; with exact NeuralFoil gradients it would need far fewer calls. Two optimisers of the same deterministic oracle converge to the same optimum, so a tie at convergence is expected. The contribution of the framework is to reach that value with one call and to certify it. In the improvement mode after one call, the median paired difference to that baseline after 500 calls is $-0.17$. At the single condition, a long refinement replaced, in three of five seeds, a design that XFoil rates at 119.0 by one that the oracle prefers by about 0.05 and XFoil rates at 115.4 to 115.6.

On the fixed split of the thickness-constrained benchmark the certificate covers 0.81 to 0.83 of the test conditions, below the nominal level, and the random-split mean, nominal by construction, does not explain this away. The guarantee of Proposition~\ref{prop:procedure} is marginal over the draw of calibration and test tasks, and a single split of 100 tasks can fall in the lower tail. A larger calibration set would narrow this scatter (Figure~\ref{fig:calsize}). The certificate also applies only to the task distribution on which it was calibrated, and Section~\ref{sec:res-stress} shows that the ensemble spread alone does not detect every extrapolation in the operating condition, so tasks outside the training range should be declined by a range check.

Two acceptance criteria were redefined after a verification run and before the production runs (Section~\ref{sec:setup}), and the hypotheses were pre-specified internally, not publicly registered. The \num{675600} training labels are affordable only for a fast analysis; a development model trained on \num{44400} labels passed G1 to G3, but its benchmark performance was not measured. The seven hypotheses were evaluated with a single training seed, and the other two seeds are reported alongside. The model trained without aggregation failed G2 and was evaluated only as an ablation. The comparison covers gradient-based, evolutionary and Bayesian optimisers. Other learning-based design methods, such as generative inverse design and reinforcement-learning optimisers, were not run under the present protocol. Finally, the amortisation repays its training cost only when designs are needed for many tasks, about \num{1200} for the configuration studied here.

\section{Conclusion and Future Directions} \label{sec:conclusion}

Four requirements separate a design produced by surrogate-driven optimisation from one an engineer may act upon, and this work meets each with a dedicated mechanism. Validity is built into the parameterisation. The surrogate is trained on the labels of the scoring analysis, predicts the reliability of that analysis, and is trained in rounds on its own optima. The policy and the exact inner solve make the first oracle call return a claimable design, and the certificate is calibrated over tasks so that it holds for the design the procedure selects.

CT-CST produced no invalid section in \num{48096} extreme samples and \num{2100000} sweep draws, against \SI{21}{\percent} to \SI{83}{\percent} for schemes that model the two surfaces independently.

Aggregation removed the large errors of the surrogate at its own optima while also improving its accuracy elsewhere. Together with the reliability head and the exact inner solve, it makes the first call decisive. On 100 held-out conditions the design returned after one call is ahead of each baseline after 64 calls on 99 conditions under XFoil, and level with sequential quadratic programming after 564 calls. In the improvement mode, 64 calls give the same median gain as the strongest baseline with 500 calls.

The certificate covered 0.92 to 0.96 of held-out conditions at every budget, and its mean coverage followed the nominal level across a twentyfold range of $\gamma$ and for 10 to 100 calibration tasks. It fell below nominal, at 0.81 to 0.83, on the fixed split of the constrained benchmark. Without the reliability head, three quarters of first designs could not be claimed, so the reliability of the analysis, not only the uncertainty of the surrogate, must be modelled by a certified optimiser.

Several directions follow. RANS solutions of the returned designs would test the certificate against a higher-fidelity reference, and calibrating against them would carry the guarantee to that fidelity. Learned predictors of RANS fields \cite{mehta2027ddrno} could make such a reference affordable at the scale of a calibration set. Larger calibration sets would narrow the scatter of the coverage. Conditioning the surrogate on transition location, informed by data-driven transition modelling \cite{ansari2026lpt}, and on incidence uncertainty would allow free-transition and robust design, and extensions to multi-point, multi-objective and transonic problems would broaden the reach of the framework.

\section*{Data Availability}
Data will be made available on request. 

\section*{Declaration of Generative AI and AI-Assisted Technologies}
The authors declare that generative AI and AI-assisted technologies were used
solely to improve the grammar and readability of this manuscript. All
scientific content remains the responsibility of the authors.

\section*{CRediT authorship contribution statement}
\textbf{Piyush S. Bhati:} Conceptualization, Methodology, Formal analysis, Software, Investigation, Visualization, Writing -- original draft. \textbf{Taksh A. Mehta:} Conceptualization, Data curation, Investigation, Validation, Software, Writing -- review \& editing. \textbf{Harshal D. Akolekar:} Writing -- review \& editing, Supervision, Resources, Project administration, Funding acquisition, Conceptualization.

\section*{Declaration of competing interest}
The authors declare that they have no known competing financial interests or personal relationships.

\footnotesize
\bibliographystyle{elsarticle-num}
\bibliography{references}

@article{jameson1988,
  author  = {Jameson, A.},
  title   = {Aerodynamic design via control theory},
  journal = {Journal of Scientific Computing},
  volume  = {3},
  year    = {1988},
  pages   = {233--260}
}

@article{martins2022,
  author  = {Martins, J. R. R. A.},
  title   = {Aerodynamic design optimization: challenges and perspectives},
  journal = {Computers \& Fluids},
  volume  = {239},
  year    = {2022},
  pages   = {105391}
}

@article{skinner2018,
  author  = {Skinner, S. N. and Zare-Behtash, H.},
  title   = {State-of-the-art in aerodynamic shape optimisation methods},
  journal = {Applied Soft Computing},
  volume  = {62},
  year    = {2018},
  pages   = {933--962}
}

@article{li2022,
  author  = {Li, J. and Du, X. and Martins, J. R. R. A.},
  title   = {Machine learning in aerodynamic shape optimization},
  journal = {Progress in Aerospace Sciences},
  volume  = {134},
  year    = {2022},
  pages   = {100849}
}

@article{viquerat2021,
  author  = {Viquerat, J. and Rabault, J. and Kuhnle, A. and Ghraieb, H. and
             Larcher, A. and Hachem, E.},
  title   = {Direct shape optimization through deep reinforcement learning},
  journal = {Journal of Computational Physics},
  volume  = {428},
  year    = {2021},
  pages   = {110080}
}

@article{rabault2019,
  author  = {Rabault, J. and Kuchta, M. and Jensen, A. and R{\'e}glade, U. and
             Cerardi, N.},
  title   = {Artificial neural networks trained through deep reinforcement
             learning discover control strategies for active flow control},
  journal = {Journal of Fluid Mechanics},
  volume  = {865},
  year    = {2019},
  pages   = {281--302}
}

@article{schulman2017,
  author  = {Schulman, J. and Wolski, F. and Dhariwal, P. and Radford, A. and
             Klimov, O.},
  title   = {Proximal policy optimization algorithms},
  journal = {arXiv preprint arXiv:1707.06347},
  year    = {2017}
}

@inproceedings{haarnoja2018,
  author    = {Haarnoja, T. and Zhou, A. and Abbeel, P. and Levine, S.},
  title     = {Soft actor-critic: off-policy maximum entropy deep reinforcement
               learning with a stochastic actor},
  booktitle = {Proceedings of the International Conference on Machine Learning
               (ICML)},
  year      = {2018}
}

@inproceedings{fujimoto2018,
  author    = {Fujimoto, S. and van Hoof, H. and Meger, D.},
  title     = {Addressing function approximation error in actor-critic methods},
  booktitle = {Proceedings of the International Conference on Machine Learning
               (ICML)},
  year      = {2018}
}

@article{thuerey2020,
  author  = {Thuerey, N. and Wei{\ss}enow, K. and Prantl, L. and Hu, X.},
  title   = {Deep learning methods for {Reynolds}-averaged {Navier--Stokes}
             simulations of airfoil flows},
  journal = {AIAA Journal},
  volume  = {58},
  year    = {2020},
  pages   = {25--36}
}

@article{sekar2019,
  author  = {Sekar, V. and Zhang, M. and Shu, C. and Khoo, B. C.},
  title   = {Inverse design of airfoil using a deep convolutional neural
             network},
  journal = {AIAA Journal},
  volume  = {57},
  year    = {2019},
  pages   = {993--1003}
}

@article{li2019,
  author  = {Li, J. and Bouhlel, M. A. and Martins, J. R. R. A.},
  title   = {Data-based approach for fast airfoil analysis and optimization},
  journal = {AIAA Journal},
  volume  = {57},
  year    = {2019},
  pages   = {581--596}
}

@inproceedings{bonnet2022,
  author    = {Bonnet, F. and Mazari, J. A. and Cinnella, P. and Gallinari, P.},
  title     = {{AirFRANS}: high fidelity computational fluid dynamics dataset
               for approximating {Reynolds}-averaged {Navier--Stokes} solutions},
  booktitle = {Advances in Neural Information Processing Systems (NeurIPS)},
  year      = {2022}
}

@article{du2021,
  author  = {Du, X. and He, P. and Martins, J. R. R. A.},
  title   = {Rapid airfoil design optimization via neural networks-based
             parameterization and surrogate modeling},
  journal = {Aerospace Science and Technology},
  volume  = {113},
  year    = {2021},
  pages   = {106701}
}

@article{su2024inverse,
  author  = {Su, Jing and Sun, Gang and Tao, Jun},
  title   = {A novel inverse design method for morphing airfoil based on deep
             reinforcement learning},
  journal = {Aerospace Science and Technology},
  volume  = {146},
  year    = {2024},
  pages   = {108895}
}

@article{liu2023airfoil,
  author  = {Liu, Jiaqi and Chen, Rong-Yuan and Lou, Jinhua and Chen, Rongqian},
  title   = {Airfoils optimization based on deep reinforcement learning to
             improve the aerodynamic performance of rotors},
  journal = {Aerospace Science and Technology},
  volume  = {143},
  year    = {2023},
  pages   = {108737}
}

@article{deep2024comprehensive,
  author  = {Ma, Hao and Liu, Jianing and Ye, Mai and Haidn, Oskar J.},
  title   = {A comprehensive deep learning geometric shape optimization
             framework with field prediction surrogate and reinforcement
             learning},
  journal = {Physics of Fluids},
  volume  = {36},
  number  = {4},
  pages   = {045154},
  year    = {2024},
  doi     = {10.1063/5.0198981}
}

@article{bhola2023multifidelity,
  author  = {Bhola, Sahil and Pawar, Suraj and Balaprakash, Prasanna and
             Maulik, Romit},
  title   = {Multi-fidelity reinforcement learning framework for shape
             optimization},
  journal = {Journal of Computational Physics},
  volume  = {482},
  pages   = {112018},
  year    = {2023},
  doi     = {10.1016/j.jcp.2023.112018}
}

@article{kulfan2008,
  author  = {Kulfan, B. M.},
  title   = {Universal parametric geometry representation method},
  journal = {Journal of Aircraft},
  volume  = {45},
  year    = {2008},
  pages   = {142--158}
}

@article{hickshenne1978,
  author  = {Hicks, R. M. and Henne, P. A.},
  title   = {Wing design by numerical optimization},
  journal = {Journal of Aircraft},
  volume  = {15},
  year    = {1978},
  pages   = {407--412}
}

@incollection{sobieczky1999,
  author    = {Sobieczky, H.},
  title     = {Parametric airfoils and wings},
  booktitle = {Recent Development of Aerodynamic Design Methodologies},
  series    = {Notes on Numerical Fluid Mechanics},
  volume    = {65},
  publisher = {Vieweg},
  year      = {1999},
  pages     = {71--87}
}

@article{sederberg1986,
  author  = {Sederberg, T. W. and Parry, S. R.},
  title   = {Free-form deformation of solid geometric models},
  journal = {ACM SIGGRAPH Computer Graphics},
  volume  = {20},
  year    = {1986},
  pages   = {151--160}
}

@article{masters2017,
  author  = {Masters, D. A. and Taylor, N. J. and Rendall, T. C. S. and
             Allen, C. B. and Poole, D. J.},
  title   = {Geometric comparison of aerofoil shape parameterization methods},
  journal = {AIAA Journal},
  volume  = {55},
  year    = {2017},
  pages   = {1575--1589}
}

@article{chen2020,
  author  = {Chen, W. and Chiu, K. and Fuge, M.},
  title   = {Airfoil design parameterization and optimization using
             {B{\'e}zier} {GAN} and automatic relevance determination},
  journal = {AIAA Journal},
  volume  = {58},
  year    = {2020},
  pages   = {4723--4735}
}

@article{yonekura2021,
  author  = {Yonekura, K. and Suzuki, K.},
  title   = {Data-driven design exploration method using conditional
             variational autoencoder for airfoil design},
  journal = {Structural and Multidisciplinary Optimization},
  volume  = {64},
  year    = {2021},
  pages   = {613--624}
}

@article{rockafellar2000,
  author  = {Rockafellar, R. T. and Uryasev, S.},
  title   = {Optimization of conditional value-at-risk},
  journal = {Journal of Risk},
  volume  = {2},
  year    = {2000},
  pages   = {21--41}
}

@article{koenker1978,
  author  = {Koenker, R. and Bassett, G.},
  title   = {Regression quantiles},
  journal = {Econometrica},
  volume  = {46},
  year    = {1978},
  pages   = {33--50}
}

@inproceedings{bellemare2017,
  author    = {Bellemare, M. G. and Dabney, W. and Munos, R.},
  title     = {A distributional perspective on reinforcement learning},
  booktitle = {Proceedings of the International Conference on Machine Learning
               (ICML)},
  year      = {2017}
}

@inproceedings{dabney2018,
  author    = {Dabney, W. and Rowland, M. and Bellemare, M. G. and Munos, R.},
  title     = {Distributional reinforcement learning with quantile regression},
  booktitle = {Proceedings of the AAAI Conference on Artificial Intelligence},
  year      = {2018}
}

@inproceedings{lakshminarayanan2017,
  author    = {Lakshminarayanan, B. and Pritzel, A. and Blundell, C.},
  title     = {Simple and scalable predictive uncertainty estimation using deep
               ensembles},
  booktitle = {Advances in Neural Information Processing Systems (NeurIPS)},
  year      = {2017}
}

@inproceedings{yu2020,
  author    = {Yu, T. and Thomas, G. and Yu, L. and Ermon, S. and Zou, J. and
               Levine, S. and Finn, C. and Ma, T.},
  title     = {{MOPO}: model-based offline policy optimization},
  booktitle = {Advances in Neural Information Processing Systems (NeurIPS)},
  year      = {2020}
}

@inproceedings{kidambi2020,
  author    = {Kidambi, R. and Rajeswaran, A. and Netrapalli, P. and
               Joachims, T.},
  title     = {{MOReL}: model-based offline reinforcement learning},
  booktitle = {Advances in Neural Information Processing Systems (NeurIPS)},
  year      = {2020}
}

@inproceedings{kumar2020,
  author    = {Kumar, A. and Zhou, A. and Tucker, G. and Levine, S.},
  title     = {Conservative {Q}-learning for offline reinforcement learning},
  booktitle = {Advances in Neural Information Processing Systems (NeurIPS)},
  year      = {2020}
}

@article{levine2020,
  author  = {Levine, S. and Kumar, A. and Tucker, G. and Fu, J.},
  title   = {Offline reinforcement learning: tutorial, review, and perspectives
             on open problems},
  journal = {arXiv preprint arXiv:2005.01643},
  year    = {2020}
}

@inproceedings{papadopoulos2002,
  author    = {Papadopoulos, H. and Proedrou, K. and Vovk, V. and
               Gammerman, A.},
  title     = {Inductive confidence machines for regression},
  booktitle = {Proceedings of the European Conference on Machine Learning
               (ECML)},
  year      = {2002}
}

@article{lei2018,
  author  = {Lei, J. and G'Sell, M. and Rinaldo, A. and Tibshirani, R. J. and
             Wasserman, L.},
  title   = {Distribution-free predictive inference for regression},
  journal = {Journal of the American Statistical Association},
  volume  = {113},
  year    = {2018},
  pages   = {1094--1111}
}

@book{vovk2005,
  author    = {Vovk, V. and Gammerman, A. and Shafer, G.},
  title     = {Algorithmic Learning in a Random World},
  publisher = {Springer},
  year      = {2005}
}

@article{angelopoulos2023,
  author  = {Angelopoulos, A. N. and Bates, S.},
  title   = {Conformal prediction: a gentle introduction},
  journal = {Foundations and Trends in Machine Learning},
  volume  = {16},
  year    = {2023},
  pages   = {494--591}
}

@inproceedings{romano2019,
  author    = {Romano, Y. and Patterson, E. and Cand{\`e}s, E.},
  title     = {Conformalized quantile regression},
  booktitle = {Advances in Neural Information Processing Systems (NeurIPS)},
  year      = {2019}
}

@inproceedings{tibshirani2019,
  author    = {Tibshirani, R. J. and Barber, R. F. and Cand{\`e}s, E. J. and
               Ramdas, A.},
  title     = {Conformal prediction under covariate shift},
  booktitle = {Advances in Neural Information Processing Systems (NeurIPS)},
  year      = {2019}
}

@article{lindemann2023,
  author  = {Lindemann, L. and Cleaveland, M. and Shim, G. and Pappas, G. J.},
  title   = {Safe planning in dynamic environments using conformal prediction},
  journal = {IEEE Robotics and Automation Letters},
  volume  = {8},
  year    = {2023},
  pages   = {5116--5123}
}

@inproceedings{yang2023,
  author    = {Yang, S. and Pappas, G. J. and Mangharam, R. and Lindemann, L.},
  title     = {Safe perception-based control under stochastic sensor
               uncertainty using conformal prediction},
  booktitle = {Proceedings of the IEEE Conference on Decision and Control
               (CDC)},
  year      = {2023}
}

@incollection{drela1989,
  author    = {Drela, M.},
  title     = {{XFOIL}: an analysis and design system for low {Reynolds} number
               airfoils},
  booktitle = {Low Reynolds Number Aerodynamics},
  series    = {Lecture Notes in Engineering},
  volume    = {54},
  publisher = {Springer},
  year      = {1989},
  pages     = {1--12}
}

@article{drelagiles1987,
  author  = {Drela, M. and Giles, M. B.},
  title   = {Viscous-inviscid analysis of transonic and low {Reynolds} number
             airfoils},
  journal = {AIAA Journal},
  volume  = {25},
  year    = {1987},
  pages   = {1347--1355}
}

@book{piegl1997,
  author    = {Piegl, L. and Tiller, W.},
  title     = {The {NURBS} Book},
  publisher = {Springer},
  edition   = {2nd},
  year      = {1997}
}

@article{fannjiang2022,
  author  = {Fannjiang, C. and Bates, S. and Angelopoulos, A. N. and
             Listgarten, J. and Jordan, M. I.},
  title   = {Conformal prediction under feedback covariate shift for
             biomolecular design},
  journal = {Proceedings of the National Academy of Sciences},
  volume  = {119},
  number  = {43},
  year    = {2022},
  pages   = {e2204569119}
}

@inproceedings{trabucco2021,
  author    = {Trabucco, B. and Kumar, A. and Geng, X. and Levine, S.},
  title     = {Conservative objective models for effective offline model-based
               optimization},
  booktitle = {Proceedings of the International Conference on Machine Learning
               (ICML)},
  series    = {Proceedings of Machine Learning Research},
  volume    = {139},
  year      = {2021},
  pages     = {10358--10368}
}

@article{sharpe2025,
  author  = {Sharpe, P. D. and Hansman, R. J.},
  title   = {{NeuralFoil}: an airfoil aerodynamics analysis tool using
             physics-informed machine learning},
  journal = {arXiv preprint arXiv:2503.16323},
  year    = {2025}
}

@mastersthesis{sharpe2021,
  author = {Sharpe, P. D.},
  title  = {{AeroSandbox}: a differentiable framework for aircraft design
            optimization},
  school = {Massachusetts Institute of Technology},
  year   = {2021}
}

@article{hansen2001,
  author  = {Hansen, N. and Ostermeier, A.},
  title   = {Completely derandomized self-adaptation in evolution strategies},
  journal = {Evolutionary Computation},
  volume  = {9},
  number  = {2},
  year    = {2001},
  pages   = {159--195}
}

@techreport{kraft1988,
  author      = {Kraft, D.},
  title       = {A software package for sequential quadratic programming},
  institution = {DFVLR},
  number      = {DFVLR-FB 88-28},
  address     = {Oberpfaffenhofen, Germany},
  year        = {1988}
}

@article{waechter2006,
  author  = {W{\"a}chter, A. and Biegler, L. T.},
  title   = {On the implementation of an interior-point filter line-search
             algorithm for large-scale nonlinear programming},
  journal = {Mathematical Programming},
  volume  = {106},
  year    = {2006},
  pages   = {25--57}
}

@inproceedings{eriksson2019,
  author    = {Eriksson, D. and Pearce, M. and Gardner, J. and Turner, R. D. and
               Poloczek, M.},
  title     = {Scalable global optimization via local {Bayesian} optimization},
  booktitle = {Advances in Neural Information Processing Systems (NeurIPS)},
  year      = {2019}
}

@article{smith2006,
  author  = {Smith, James E. and Winkler, Robert L.},
  title   = {The optimizer's curse: skepticism and postdecision surprise in decision analysis},
  journal = {Management Science},
  volume  = {52},
  number  = {3},
  pages   = {311--322},
  year    = {2006}
}

@inproceedings{ross2011,
  author    = {Ross, St{\'e}phane and Gordon, Geoffrey and Bagnell, Drew},
  title     = {A reduction of imitation learning and structured prediction to no-regret online learning},
  booktitle = {Proceedings of the Fourteenth International Conference on Artificial Intelligence and Statistics (AISTATS)},
  series    = {Proceedings of Machine Learning Research},
  volume    = {15},
  pages     = {627--635},
  year      = {2011}
}

@inproceedings{vovk2012,
  author    = {Vovk, Vladimir},
  title     = {Conditional validity of inductive conformal predictors},
  booktitle = {Proceedings of the Asian Conference on Machine Learning (ACML)},
  series    = {Proceedings of Machine Learning Research},
  volume    = {25},
  pages     = {475--490},
  year      = {2012}
}

@inproceedings{stanton2023,
  author    = {Stanton, Samuel and Maddox, Wesley and Wilson, Andrew Gordon},
  title     = {Bayesian optimization with conformal prediction sets},
  booktitle = {Proceedings of the 26th International Conference on Artificial Intelligence and Statistics (AISTATS)},
  series    = {Proceedings of Machine Learning Research},
  volume    = {206},
  pages     = {959--986},
  year      = {2023}
}

@inproceedings{silver2014,
  author    = {Silver, David and Lever, Guy and Heess, Nicolas and Degris, Thomas and Wierstra, Daan and Riedmiller, Martin},
  title     = {Deterministic policy gradient algorithms},
  booktitle = {Proceedings of the 31st International Conference on Machine Learning (ICML)},
  series    = {Proceedings of Machine Learning Research},
  volume    = {32},
  pages     = {387--395},
  year      = {2014}
}

@article{amos2023,
  author  = {Amos, Brandon},
  title   = {Tutorial on amortized optimization},
  journal = {Foundations and Trends in Machine Learning},
  volume  = {16},
  number  = {5},
  pages   = {592--732},
  year    = {2023}
}

@article{jones1998,
  author  = {Jones, Donald R. and Schonlau, Matthias and Welch, William J.},
  title   = {Efficient global optimization of expensive black-box functions},
  journal = {Journal of Global Optimization},
  volume  = {13},
  number  = {4},
  pages   = {455--492},
  year    = {1998}
}

@article{alexandrov1998,
  author  = {Alexandrov, Natalia M. and Dennis, John E. and Lewis, Robert Michael and Torczon, Virginia},
  title   = {A trust-region framework for managing the use of approximation models in optimization},
  journal = {Structural Optimization},
  volume  = {15},
  number  = {1},
  pages   = {16--23},
  year    = {1998}
}

@article{sambharya2024,
  author  = {Sambharya, Rajiv and Stellato, Bartolomeo},
  title   = {Data-driven performance guarantees for classical and learned optimizers},
  journal = {Journal of Machine Learning Research},
  volume  = {26},
  number  = {171},
  pages   = {1--49},
  year    = {2025}
}

@book{nocedal2006,
  author    = {Nocedal, Jorge and Wright, Stephen J.},
  title     = {Numerical Optimization},
  edition   = {2},
  publisher = {Springer},
  address   = {New York},
  year      = {2006},
  doi       = {10.1007/978-0-387-40065-5}
}

@article{patel2023herringbone,
  author  = {Patel, R. S. and Akolekar, H. D.},
  title   = {Machine-learning based optimization of a biomimiced herringbone
             microstructure for superior aerodynamic performance},
  journal = {Engineering Research Express},
  volume  = {5},
  number  = {4},
  year    = {2023},
  pages   = {045065},
  doi     = {10.1088/2631-8695/ad0bdc}
}

@article{mehta2027ddrno,
  author  = {Mehta, T. A. and Bhati, P. S. and Akolekar, H. D.},
  title   = {{DD-RNO}: a domain-decomposed routed neural operator for airfoil
             flow prediction},
  journal = {Aerospace Science and Technology},
  volume  = {182},
  pages   = {114503},
  year    = {2027},
  url     = {https://www.sciencedirect.com/science/article/pii/S1270963826028762}
}

@misc{ansari2026lpt,
  author       = {Ansari, T. and Meena, S. K. and Patel, R. S. and
                  Akolekar, H. D.},
  title        = {Data-driven modeling of transition-trigger and
                  shear-sheltering functions for low-pressure turbine profile
                  optimization},
  howpublished = {arXiv preprint},
  year         = {2026}
}

@inproceedings{meena2026lpt,
  author    = {Meena, S. K. and Patel, R. S. and Ansari, T. and
               Akolekar, H. D.},
  title     = {A machine-learning-assisted geometry optimization pipeline for
               wake loss reduction in low-pressure turbine cascades},
  booktitle = {Proceedings of IMECE-India 2026},
  address   = {Chennai, India},
  note      = {Paper IMECE-INDIA-188854},
  year      = {2026}
}

@book{abbott1959,
  author    = {Abbott, I. H. and von Doenhoff, A. E.},
  title     = {Theory of Wing Sections},
  publisher = {Dover Publications},
  address   = {New York},
  year      = {1959}
}

\end{document}